\documentclass[10pt,twocolumn,letterpaper]{article}

\usepackage[pagenumbers]{cvpr}

\usepackage{tabularx}
\usepackage{colortbl}

\definecolor{cvprblue}{rgb}{0.21,0.49,0.74}
\usepackage[pagebackref,breaklinks,colorlinks,allcolors=cvprblue]{hyperref}

\newcommand{\papersource}[1]{{\tiny\color{blue}#1}}
\renewcommand{\paragraph}[1]{\vspace{.4em}\noindent\textbf{#1}}

\newcommand{\aff}[1]{\textsuperscript{#1}}
\newcommand{\authsep}{\hspace{0.8em}}
\newcommand{\afflogo}[3]{\aff{#1}\,\includegraphics[height=#2]{figs/logos/#3}}

\makeatletter
\newcommand{\titlenote}[1]{\begin{NoHyper}\let\thefootnote\relax
  \renewcommand{\@makefntext}[1]{\noindent##1}\footnotetext{#1}\end{NoHyper}}
\makeatother

\title{GaussPilot: Querying Gaussian Futures for End-to-End Autonomous Driving}

\author{%
Rui Song\aff{1*\dag} \authsep
Yuhan Zhou\aff{1*} \authsep
Tianhui Cai\aff{1*} \authsep
Yuxiao Chen\aff{2} \authsep
Maximilian Igl\aff{2} \authsep
George Wilfert\aff{1}\\[2pt]
Yun Zhang\aff{1} \authsep
Wenhao Ding\aff{2} \authsep
Boris Ivanovic\aff{2\dag} \authsep
Marco Pavone\aff{2,3} \authsep
Jiaqi Ma\aff{1}\\[14pt]
\afflogo{1}{13pt}{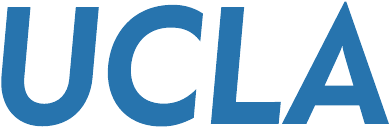} \qquad\quad
\afflogo{2}{15pt}{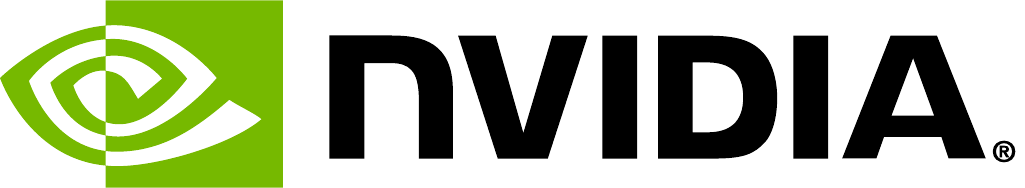} \qquad\quad
\afflogo{3}{15pt}{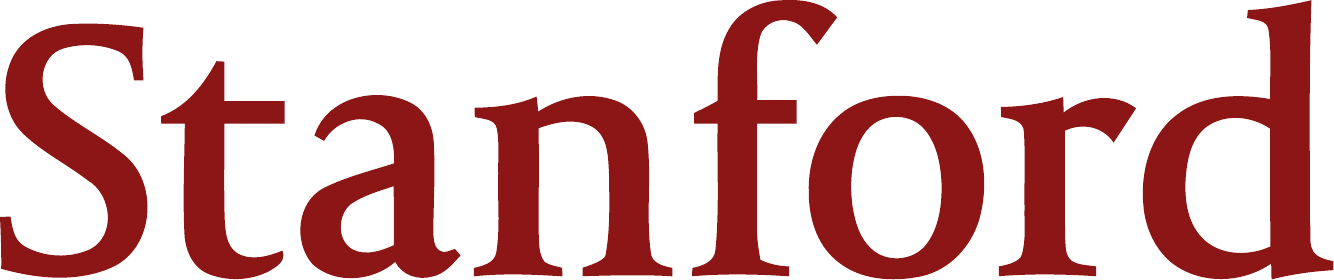}\\[10pt]
{\normalsize Project page: \href{https://gausspilot.github.io/}{\texttt{https://gausspilot.github.io}}}
}

\begin{document}
\maketitle
\titlenote{\aff{*}Equal contribution \qquad \aff{\dag}Project lead}

\begin{abstract}
Recent work has explored accurate future prediction to improve end-to-end autonomous driving by anticipating scene evolution and potential risks. However, perfect future prediction is neither realistic nor necessary for effective planning. Instead, an effective planner should remain robust to inevitable prediction errors.
To address this challenge, we propose \textbf{GaussPilot}, a Gaussian-based planning framework that leverages imperfect future predictions through three key components:
(i) a \textbf{Gaussian Scene Forecaster} predicts future spatial attributes and latent features, providing structured future information without requiring explicit scene reconstruction;
(ii) a \textbf{Predictive Trajectory Generator} generates candidate trajectories by leveraging both observed and predicted Gaussian representations, enabling planning to anticipate future scene evolution;
and (iii) a \textbf{Latent Simulator Proxy} evaluates these trajectories through spatiotemporal Gaussian attention, learns planning utility from simulator supervision, and guides trajectory generation through differentiable optimization.
By querying Gaussian features, GaussPilot enables future-aware planning without requiring accurate future scene reconstruction.
Our experiments show that GaussPilot achieves top-ranking performance on both open-loop (NAVSIM v1 and v2) and closed-loop (NavSafe-$\infty$) benchmarks, while demonstrating robust planning under increasingly severe future prediction errors.
\end{abstract}

\section{Introduction}
\label{sec:intro}

\begin{figure}[t]
    \centering
\includegraphics[width=\linewidth]{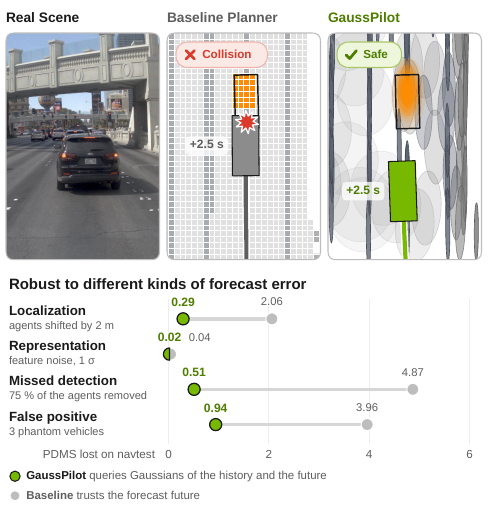}
\captionsetup{skip=3pt}
 \caption{\textbf{Planning with imperfect predictions.}
GaussPilot uses trajectory-conditioned Gaussian querying over both historical observations and future predictions.
Compared to a future-BEV baseline that relies more heavily on predicted futures, GaussPilot achieves more robust planning performance across different types and severities of prediction errors, as shown by the PDMS results.
}
    \label{fig:teaser}
    \vspace{-0.5cm}
\end{figure}

End-to-end autonomous driving systems often anticipate how the surrounding environment may evolve based on raw sensor inputs, such as camera images and LiDAR point clouds, before planning the ego vehicle's next motion \cite{zhou2026autovla, li2024hydra, liao2025diffusiondrive, sun2025sparsedrive, chitta2022transfuser,hu2023planning}. Future prediction provides a natural way to make such information available. Recent studies have leveraged world models to improve driving through future feature prediction~\cite{li2025enhancing, li2026drivevla, zhou2026drivedreamer, zheng2025world4drive, zhang2026resworld}, or to evaluate candidate trajectories using predicted bird's-eye-view (BEV) states~\cite{li2025end}. These approaches establish a useful connection between forecasting and planning, where information about future scene evolution can support decisions made from current observations.

However, using the predicted future information to enhance the planning remains challenging when there are errors in the predictions. Over-reliance on imperfect predictions tends to make a model have incorrect assessments of potential collisions and free space, hence negatively affecting trajectory planning and selection. This limitation motivates us to design an interface that allows the planner to integrate future information from different locations and times in a robust way. By attending to both future predictions and actual observations, the planner can still benefit from future information even when the predictions are spatially and temporally imperfect.

Gaussian representations provide a natural basis for this interface. An explicit Gaussian associates a learned feature with a spatial center and extent, making geometric information available alongside latent scene content~\cite{huang2024gaussianformer,jiang2025gausstr}. GaussianFusion~\cite{liu2026gaussianfusion} has demonstrated how such representations can integrate multi-sensor observations and support trajectory refinement. We build on this Gaussian representation to expose predicted scene evolution through trajectory-conditioned queries. The focus is on how candidates retrieve spatial and temporal evidence from a shared forecast.

We introduce \textbf{GaussPilot}, an end-to-end driving framework that plans by querying history and future Gaussian scene representations. Given a short observation history encoded by a frozen GaussianFusion encoder, our \emph{Gaussian Scene Forecaster} (GSF) predicts future Gaussian features, which are then combined with observed Gaussians to form a shared scene memory. A \emph{Predictive Trajectory Generator} (PTG) proposes candidate trajectories, while a \emph{Latent Simulator Proxy} (LSP) evaluates them by querying this memory conditioned on each trajectory. This allows each trajectory to access reliable information from history and predicted representations across different locations and times, even when future predictions are imperfect, as shown in Fig.~\ref{fig:teaser}. The scene forecast is computed only once and shared across candidates, enabling trajectory evaluation directly in feature space without decoding future occupancy maps. We evaluate GaussPilot on open-loop NAVSIM~\cite{dauner2024navsim} and closed-loop NavSafe-$\infty$~\cite{bao2026navsafe}, achieving 93.9 PDMS on NAVSIM v1~\cite{dauner2024navsim}, 91.3 EPDMS on NAVSIM v2~\cite{Cao2025CORL}, and 71.92 Driving Score with a 57.71\% Success Rate on NavSafe-$\infty$, demonstrating leading performance across both evaluation settings.

\par
\noindent\textbf{Contributions.} Our contributions are threefold: (\emph{i}) we introduce GaussPilot, an end-to-end driving framework that predicts future Gaussian scene representations and uses them alongside current observations for trajectory generation and evaluation; (\emph{ii}) we develop a trajectory-conditioned Gaussian querying mechanism that allows the planner to gather information from different spatial locations and prediction times. We demonstrate that this approach enables effective planning even when future predictions are imperfect; and (\emph{iii}) we show that GaussPilot achieves leading performance on both open-loop NAVSIM and closed-loop NavSafe-$\infty$ benchmarks, demonstrating the effectiveness of future-aware Gaussian-based planning.

\section{Related work}

\paragraph{End-to-end planning and trajectory scoring.}
End-to-end planners map sensor observations directly to future ego trajectories. Early methods regress the ego trajectory from a learned scene representation, often supervised with intermediate perception and prediction tasks such as detection, mapping, and motion forecasting~\cite{chitta2022transfuser,hu2023planning,jiang2023vad,sun2025sparsedrive}. Since several trajectories can be reasonable in the same scene, later methods produce multiple candidates, either by predicting a distribution over a discrete trajectory vocabulary~\cite{jiang2026vadv2,li2024hydra} or by generating trajectories with diffusion and flow-matching models~\cite{liao2025diffusiondrive,xing2025goalflow,zou2025diffusiondrivev2}. Selecting among candidates is commonly done by scoring each trajectory. Such evaluations use either rule-based scores computed by forward-simulating each proposal~\cite{dauner2023parting} or scorers trained to predict simulator-based metrics~\cite{li2024hydra,yao2026drivesuprim,guo2026ipad,kirby2026driving}. Another line of work optimizes trajectory generators with reinforcement learning, using rewards derived from simulator scores~\cite{xiong2026recogdrive,zhou2026autovla,zou2025diffusiondrivev2,sheng2026explorevla}. Our LSP learns to estimate simulator-based planning scores from observed and predicted Gaussian scene features, using candidate trajectories as queries. It guides PTG optimization and compares candidates at inference.

\paragraph{World models for planning.}
World models predict how a driving scene evolves and have been used to inform planning through several representations. Some image- and video-based world models predict future camera observations jointly with ego trajectories~\cite{zhang2025epona}, while others use them to compare driving maneuvers with image-based rewards~\cite{wang2024driving} or as auxiliary supervision and intermediate reasoning for vision-language-action planners~\cite{li2026drivevla,zeng2026futuresightdrive}. Occupancy-based world models forecast 3D semantic occupancy, which can be predicted jointly with ego motion~\cite{zheng2024occworld} or conditioned on ego actions and evaluated with occupancy-based planning costs~\cite{yang2025driving}, while recent tokenizers improve the efficiency of long-horizon occupancy forecasting~\cite{liao2025i2world}. Other methods predict future scene features without decoding them into images or occupancy. Latent world models predict future features from current features and ego trajectories as a self-supervised objective~\cite{li2025enhancing,zheng2025world4drive}, and BEV world models predict future BEV features that are used to refine~\cite{zhang2026resworld} or evaluate~\cite{li2025end} candidate trajectories. Closest to our LSP, WoTE \cite{li2025end} rolls out a future BEV state for every candidate trajectory and scores each candidate from these states with a reward model trained on simulator scores, and World4Drive \cite{zheng2025world4drive} similarly predicts a separate future latent for each driving intention before selecting a trajectory. These candidate-conditioned approaches associate different trajectories or intentions with separate future predictions. GaussPilot predicts a Gaussian future shared by all candidates, and evaluates each trajectory through attention over observed and predicted scene tokens without decoding future images, occupancy, or a dense BEV grid.

\paragraph{Gaussian representations for driving.}
Gaussian primitives have emerged as a sparse, spatially structured alternative to dense voxel and BEV grids for representing driving scenes. For perception, semantic Gaussians refined from camera or LiDAR features are converted into 3D occupancy~\cite{huang2024gaussianformer,huang2025gaussianformer,zhao2026gaussianformer3d,jiang2025gausstr,boeder2025gaussianflowocc}, and differentiable splatting is used to build BEV features or to provide rendering-based supervision~\cite{chabot2025gaussianbev,lu2025toward,gan2025gaussianocc,chambon2025gaussrender}. Per-scene 3DGS reconstructions of driving logs also serve as sensor simulators for closed-loop evaluation and reinforcement learning~\cite{yan2024street,zhou2024drivinggaussian,hess2025splatad,zhou2025hugsim,gao2026rad}. Beyond single frames, several works model how Gaussian scenes evolve over time: they propagate historical Gaussians for streaming occupancy, forecast future occupancy and motion with Gaussian world models, or pre-train Gaussian-centric latent world models~\cite{zuo2025gaussianworld,feng2025gaussian,chen2026gem,zhu2026dlwm,deng2026gaussiandwm}. A smaller set of methods plans from Gaussians directly, using forecast Gaussian flows, jointly learned Gaussian simulators, or a cascade planning head that queries current-frame Gaussians~\cite{zheng2024gaussianad,feng2025gaussian,chen2026gem,liu2026gaussianfusion}. GaussPilot forecasts the planar Gaussians of a frozen encoder~\cite{liu2026gaussianfusion}, including their features, centers, scales, and orientations, as residual updates. It keeps the forecast as a shared token representation and evaluates candidate trajectories through spatiotemporal attention over observed and predicted Gaussian features.

\begin{figure*}[t]
    \centering
    \includegraphics[width=\linewidth]{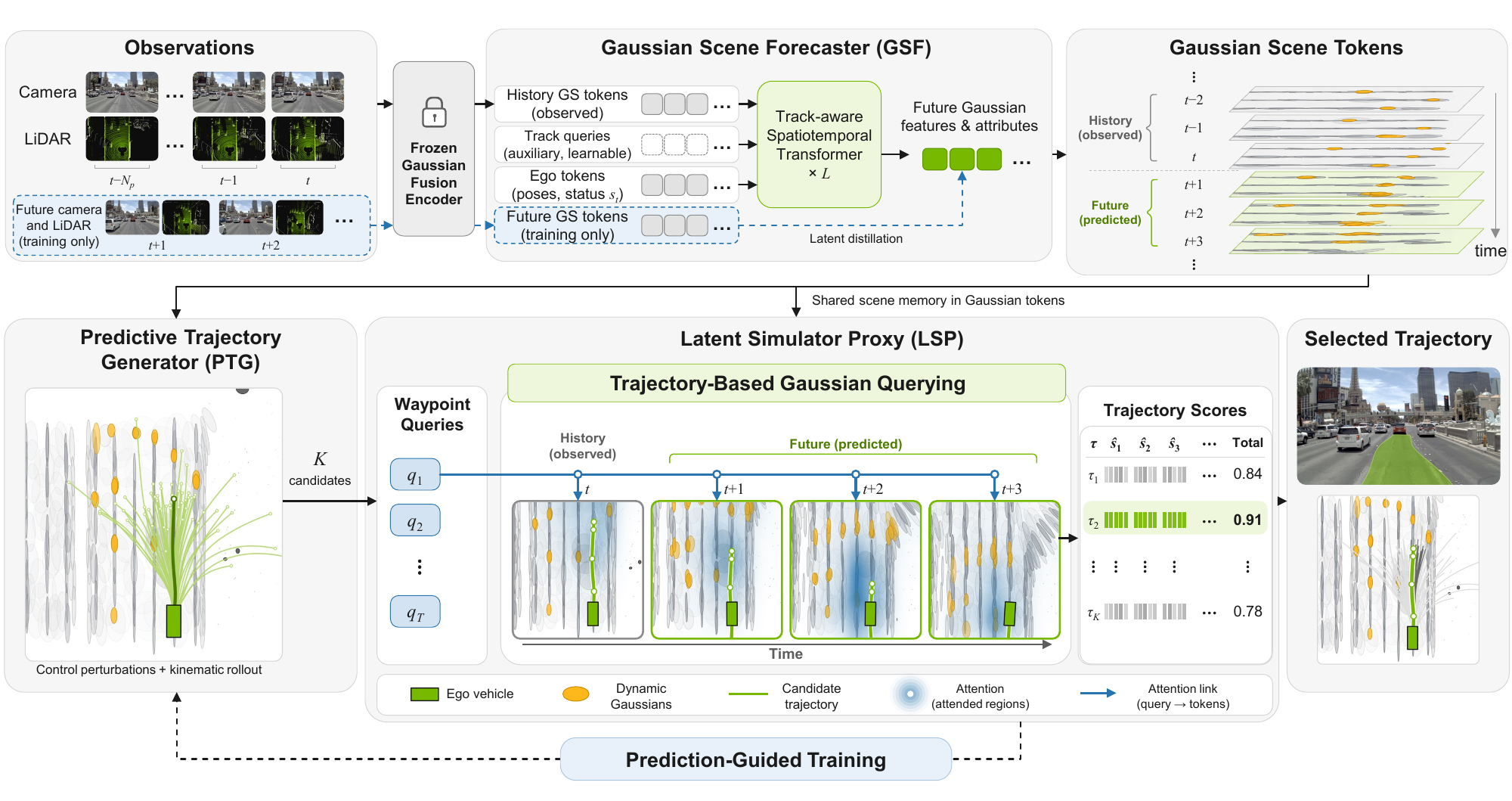}
    \captionsetup{skip=2pt}
    \caption{\textbf{Overview of GaussPilot.}
    A frozen encoder extracts historical Gaussian representations, and GSF forecasts future features and spatial attributes. PTG generates candidate trajectories from their shared scene memory. LSP uses waypoint queries to gather evidence across locations and times, predicts simulator sub-scores, and selects a trajectory. Teacher tokens encoded from future sensors supervise GSF during training. Simulator feedback trains LSP and guides PTG optimization.}
    \label{fig:system}
    \vspace{-6pt}
\end{figure*}

\section{Method}
\label{sec:method}

GaussPilot uses predicted scene evolution to inform planning while retaining evidence from observed history. A Gaussian Scene Forecaster (GSF) predicts future Gaussian tokens, which are combined with historical tokens into a shared scene memory. A Predictive Trajectory Generator (PTG) proposes candidate trajectories from this memory, and a Latent Simulator Proxy (LSP) evaluates them through trajectory-conditioned queries. These queries gather evidence across locations and times, so that useful information in imperfect forecasts remains accessible alongside actual observations.

As shown in Fig.~\ref{fig:system}, at frame $t$, GaussPilot receives historical sensor observations $o_{t-N_p:t}$, the corresponding ego poses, and the current ego status $s_t$. The history contains $N_p$ preceding frames and the current frame, while $N_f$ future frames define the planning horizon, with consecutive frames $\Delta t$ apart. The output is a trajectory $\tau=(p_1,\ldots,p_T)\in\mathbb{R}^{T\times3}$, where $p_j=(x_j,y_j,\psi_j)$ gives planar position and heading in the current ego frame at step $t+j$, for $j=1,\ldots,T$ and $T=N_f$. The framework is summarized as
\begin{equation}
\begin{aligned}
\hat{\mathcal{G}}_{t+1:t+N_f}
  &= \mathrm{GSF}_{\phi}(\mathcal{H}_t),\\
\mathcal{Z}
  &= \mathcal{E}_{\eta}\big(
     \mathcal{G}_{t-N_p:t},\hat{\mathcal{G}}_{t+1:t+N_f},s_t\big),\\
\{\tau_k\}_{k=1}^{K}
  &= \mathrm{PTG}_{\theta}(\mathcal{Z};v_0),\\
\hat{\tau}
  &= \arg\max_{\tau\in\{\tau_k\}_{k=1}^{K}}
     \hat{S}_{\xi}(\tau,\mathcal{Z}),
\end{aligned}
\label{eq:planning_formulation}
\end{equation}
where $K$ is the number of candidates, $\hat{\tau}$ is the selected trajectory, and $v_0$ is the current speed. $\mathcal{H}_t$ collects historical Gaussian tokens, sensor features, and ego information. $\mathcal{E}_{\eta}$ constructs the shared scene memory. $\hat{S}_{\xi}$ is the LSP score. The parameter groups $\phi,\eta,\theta,\xi$ belong to GSF, the memory embedding, PTG, and LSP, respectively.

\subsection{Gaussian scene forecaster}
\label{sec:scene_memory}

\paragraph{Gaussian scene representation.}
The frozen GaussianFusion encoder~\cite{liu2026gaussianfusion} represents each frame $i$ as a set $\mathcal{G}_i$ of $N$ Gaussian tokens, indexed by slots $n=1,\ldots,N$. Each token carries a feature $f_{i,n}$. Its geometric attributes, when available, are $a_{i,n}=(\mu_{i,n},g_{i,n})$: $\mu_{i,n}\in\mathbb{R}^{2}$ is a BEV center, and $g_{i,n}$ collects log-scale values and a planar unit heading vector. We write $f_i$ and $a_i$ for the features and available attributes of frame $i$, arranged in slot order. Hats on Gaussian features and attributes denote GSF predictions. Keeping latent features and available geometry together exposes scene content and spatial structure to the trajectory-conditioned querying in Sec.~\ref{sec:scene_evaluation}.

Historical frames are encoded independently, and centers and headings are transformed into the ego frame at time $t$. The encoder reuses the same slot queries and initial anchors across frames. This provides fixed indices for temporal attention and regression without cross-frame matching, but does not guarantee persistent object identities.

\paragraph{Spatiotemporal forecasting.}
GSF embeds the historical scene tokens and adds $N_q$ learnable track queries. These queries are trained with auxiliary track supervision to provide object-level temporal information.

The forecasting backbone contains $L$ Transformer blocks combining (i) temporal self-attention across frames at each Gaussian-slot and track-query index; (ii) spatial self-attention within each frame; (iii) deformable cross-attention~\cite{zhu2021deformable,li2024bevformer} to historical camera and LiDAR features; and (iv) cross-attention from future tokens to historical Gaussian and track representations.

After the $L$ blocks, linear heads decode the future tokens into features and available geometric attributes as residuals relative to the current-frame slot:
\begin{equation}
\begin{aligned}
\hat{f}_{t+j,n}&=f_{t,n}+\Delta f_{j,n},\\
\hat{a}_{t+j,n}&=a_{t,n}\oplus\Delta a_{j,n},
\end{aligned}
\label{eq:scene_evolution}
\end{equation}
for $j=1,\ldots,N_f$. Feature updates apply to all slots, and attribute updates apply only to slots that carry both a center and geometric attributes. The operator $\oplus$ adds residuals to the centers and log-scales and normalizes the heading vector. The prediction heads are zero-initialized, so forecasting starts from a static copy of the current representation.

\paragraph{Forecast supervision.}
Following feature-space forecasting~\cite{karypidis2026dino}, we train GSF by distilling teacher tokens extracted from logged future sensors with the frozen encoder. Logged future ego poses are used only to align target geometry to the current ego frame and are not provided to GSF. The training objective is
\begin{equation}
\begin{aligned}
\mathcal{L}_{\mathrm{GSF}}
 ={}&\sum_{j=1}^{N_f}\Big[
 \ell_f(\hat{f}_{t+j},f_{t+j})
 +\ell_a(\hat{a}_{t+j},a_{t+j})\Big]\\
 &+\lambda_{\mathrm{trk}}\mathcal{L}_{\mathrm{trk}},
\end{aligned}
\label{eq:latent_distillation}
\end{equation}
where $\ell_f$ aggregates token-feature smooth-$\ell_1$ losses over all slots, while $\ell_a$ combines weighted center and geometry smooth-$\ell_1$ losses over corresponding slots with available predicted and teacher attributes. Unhatted future features and attributes are teacher targets.
GSF predicts the representation that will be used directly by the planner, without decoding future images or occupancy.
$\mathcal{L}_{\mathrm{trk}}$ provides auxiliary supervision
from annotated tracks, weighted by $\lambda_{\mathrm{trk}}\geq0$.
After pretraining, GSF is frozen. Track queries remain internal forecasting states of GSF at inference and are not passed to the planner.

\paragraph{Shared scene memory.}
To retain observed evidence while using predicted scene changes, $\mathcal{E}_{\eta}$ embeds historical and forecast tokens into a common space of width $D$. We denote the history and future frame indices by $\mathcal{I}_{\mathrm{h}}=\{t-N_p,\ldots,t\}$ and $\mathcal{I}_{\mathrm{f}}=\{t+1,\ldots,t+N_f\}$, with $\mathcal{I}=\mathcal{I}_{\mathrm{h}}\cup\mathcal{I}_{\mathrm{f}}$. For $i\in\mathcal{I}_{\mathrm{h}}$, $\bar f_{i,n}$ and $\bar a_{i,n}=(\bar\mu_{i,n},\bar g_{i,n})$ denote observed features and available attributes. For $i\in\mathcal{I}_{\mathrm{f}}$, they denote GSF predictions. Each scene token is embedded as
\begin{equation}
z_{i,n}=\mathrm{Proj}_{\eta}(\bar f_{i,n})+\chi_n+h_{i,n}
        +\gamma_{\mathrm{time}}(\delta_i),
\label{eq:scene_tokens}
\end{equation}
where $\mathrm{Proj}_{\eta}$ applies layer normalization and a linear projection. The learned type embedding $\chi_n$ indicates whether slot $n$ carries geometry. The geometric embedding $h_{i,n}=\rho\big(\gamma(\bar\mu_{i,n}),\gamma(\bar g_{i,n})\big)$ uses an MLP $\rho$ and sinusoidal encodings $\gamma$. Relative time $\delta_i=(i-t)\Delta t$ in seconds is encoded by the fixed sinusoidal function $\gamma_{\mathrm{time}}$. All terms in Eq.~\eqref{eq:scene_tokens} have dimension $D$. Stacking $z_{i,n}$ for $i\in\mathcal{I}$ and $n=1,\ldots,N$, together with one ego-status embedding $z_{\mathrm{ego}}$, gives $\mathcal{Z}\in\mathbb{R}^{N_Z\times D}$, where $N_Z=(N_p+1+N_f)N+1$.

\subsection{Predictive trajectory generator}
\label{sec:control_proposals}

PTG uses a Transformer decoder whose planning query attends to $\mathcal{Z}$, conditioning candidate generation on both observations and predicted scene evolution. Additional agent queries receive an auxiliary detection loss. The nominal-control predictor $\pi_{\theta}$ uses a $\tanh$ head to produce $c_{\theta}=\pi_{\theta}(\mathcal{Z})\in[-1,1]^{T\times2}$. An affine map $\mathcal{U}$ acts at each step to produce bounded physical controls $u_j=(\alpha_j,\kappa_j)$, denoting acceleration and path curvature. The differentiable planar kinematic rollout $\mathrm{Roll}$ maps this control sequence to a trajectory from the current ego pose and speed $v_0$. As in differentiable motion planning~\cite{huang2023differentiable}, the control-to-trajectory mapping allows trajectory-level gradients to reach the controls (refer to Sec.~\ref{sec:utility_learning}).

PTG generates candidates by perturbing the normalized controls:
\begin{equation}
\begin{aligned}
c^{(k)}&=\operatorname{clip}_{[-1,1]}
          \big(c_{\theta}+\sigma_k\epsilon_k\big),\\
\tau_k&=\mathrm{Roll}\big(\mathcal{U}(c^{(k)});v_0\big).
\end{aligned}
\label{eq:control_candidates}
\end{equation}
Here $\epsilon_k\in\mathbb{R}^{T\times2}$ is a control perturbation, and its scale $\sigma_k\geq0$ cycles through a predefined set across candidates.
The nominal plan is retained with $\epsilon_1=0$.
These candidates explore local variations in speed and curvature for the evaluation by LSP.

\subsection{Latent simulator proxy}
\label{sec:scene_evaluation}

An interaction may remain informative even when its predicted location or timing is inaccurate. LSP therefore evaluates each candidate by gathering evidence across locations and times from the shared Gaussian memory. Following simulator-supervised~\footnote{The following “simulator” refers to the official (E)PDM-Scorer~\cite{dauner2024navsim} operating on ground truth, not our Latent Simulator Proxy (LSP).} trajectory scoring~\cite{li2024hydra,sima2025centaur}, LSP maps the retrieved information to planning sub-scores.

\paragraph{Waypoint queries.}
For a candidate $\tau$, we omit its index $k$ from the query notation. We encode each waypoint's position, heading, and time to make retrieval depend on the motion being evaluated:
\begin{equation}
q_j=\omega(x_j,y_j,\sin\psi_j,\cos\psi_j)
    +\gamma_{\mathrm{time}}(j\Delta t),
\label{eq:query_interface}
\end{equation}
where $\omega$ is an MLP, $j=1,\ldots,T$, and $\gamma_{\mathrm{time}}$ is shared with Eq.~\eqref{eq:scene_tokens}. A learnable summary query $q_0$ aggregates trajectory-level information.

\paragraph{Trajectory-based Gaussian querying.}
LSP contextualizes the scene memory once per scene by alternating self-attention within frames and across all frames, giving $\tilde{\mathcal{Z}}$ with tokens $\tilde z_{i,n}$. All candidates query this same contextualized memory. Each candidate's queries attend to one another and cross-attend to $\tilde{\mathcal{Z}}$, with access to all historical and predicted tokens. For one attention head, with its index omitted, the logit between waypoint query $q_j$ and a Gaussian token $(i,n)$ with an available center is
\begin{equation}
\begin{aligned}
e_{j,(i,n)}={}&
\frac{(W_Qq_j)^{\top}(W_K\tilde z_{i,n})}{\sqrt{d}}\\
&+b\!\left(R(\psi_j)^{\top}(\bar\mu_{i,n}-p_j^{xy})\right),
\end{aligned}
\label{eq:trajectory_scene_attention}
\end{equation}
where $q_j$ denotes the current query state at this attention block, $W_Q,W_K\in\mathbb{R}^{d\times D}$ are learned projections, and $d$ is the per-head query/key width. With $p_j^{xy}=(x_j,y_j)^{\top}$ and the planar rotation $R(\psi_j)$, the learned per-head map $b$ receives the Gaussian center expressed in the frame of waypoint $j$. It returns a scalar bias sampled bilinearly with zero padding. For the summary query and tokens without a center, including the ego-status token, only the dot-product term is used. A softmax over all $N_Z$ memory tokens produces attention weights. The bias uses Gaussian geometry as a soft spatial cue while keeping information at other locations and times accessible.

\paragraph{Trajectory scoring.}
After query self- and cross-attention, a linear head followed by a sigmoid maps the output summary query to one sub-score per simulator metric, forming $\hat{\mathbf{s}}(\tau,\mathcal{Z})=(\hat{s}_m(\tau,\mathcal{Z}))_{m\in\mathcal{M}}$ with entries in $[0,1]$. The LSP score is
\begin{equation}
\hat{S}_{\xi}(\tau,\mathcal{Z})
 =\Phi\big(\hat{\mathbf{s}}(\tau,\mathcal{Z})\big),
\label{eq:trajectory_utility}
\end{equation}
where $\mathcal{M}$ is the benchmark-specific metric set and $\Phi$ is the fixed score aggregation rule. The sub-scores assess aspects such as collision avoidance, driving-rule compliance, progress, and comfort~\cite{dauner2024navsim,Cao2025CORL}. The highest-scoring candidate is selected. Neither future sensor observations nor simulator evaluations are needed at inference.

\subsection{Prediction-guided training}
\label{sec:utility_learning}

The GaussianFusion encoder and pretrained GSF remain frozen during planner training, while the memory embedding $\mathcal{E}_{\eta}$ is trained jointly with PTG and LSP. We first initialize PTG with an $\ell_1$ behavior-cloning (BC) loss and its auxiliary detection loss. Training then alternates between collecting simulator-scored candidates and optimizing on an accumulated buffer. LSP is warmed up before its scores are used to optimize PTG.

\paragraph{Simulator feedback.}
For each training scene indexed by $\nu$, the simulator scores the nominal plan and its perturbations against the logged future, yielding a sub-score vector $\mathbf{s}=(s_m)_{m\in\mathcal{M}}$ with entries in $[0,1]$. The buffer $\mathcal{B}$ accumulates records $(\nu,\tau,\mathbf{s})$ across rounds. We write $\mathcal{B}_{\nu}$ for the trajectories buffered for scene $\nu$, and $S_{\nu}(\tau)=\Phi(\mathbf{s})$ for the aggregate simulator score in the corresponding record.

\definecolor{gpgreentext}{HTML}{4E7D00}
\definecolor{gptint}{HTML}{EEF6DB}
\definecolor{gpink}{HTML}{1A1A1A}
\definecolor{gpdim}{HTML}{5E5E5E}
\definecolor{gpsub}{HTML}{8C8C8C}
\definecolor{gprule}{HTML}{BDBDBD}
\definecolor{gpband}{HTML}{F0F0F0}
\newcommand{\oursrow}{\rowcolor{gptint}}
\newcommand{\ours}{\textbf{GaussPilot}}
\newcommand{\best}[1]{\textbf{\color{gpgreentext}#1}}
\newcommand{\na}{\textcolor{gprule}{--}}
\newcommand{\yes}{\checkmark}
\newcommand{\no}{\textcolor{gpsub}{$\times$}}
\newcommand{\gpmidrule}{\arrayrulecolor{gprule}\midrule\arrayrulecolor{gpink}}
\newcommand{\gpmidrulec}{\arrayrulecolor{gprule}\specialrule{\lightrulewidth}{\aboverulesep}{0pt}\arrayrulecolor{gpink}}
\newcommand{\gpbottomrulec}{\specialrule{\heavyrulewidth}{0pt}{\belowbottomsep}}
\newcommand{\grp}[2]{\multicolumn{#1}{l}{\cellcolor{gpband}\color{gpdim}\textit{#2}}}
\newcolumntype{Y}{>{\centering\arraybackslash}X}
\newcommand{\gptablesetup}{\arrayrulecolor{gpink}}
\newlength{\pmvw}\newlength{\pmvu}
\newcommand{\pmvsetup}{\settowidth{\pmvw}{\textbf{000.00}}%
  \settowidth{\pmvu}{\fontsize{5.0}{5.4}\selectfont\,$\pm$\,0.00}}
\newcommand{\pmv}[2]{\makebox[\pmvw][r]{#1}\makebox[\pmvu][l]{\fontsize{5.0}{5.4}\selectfont\color{gpsub}\,$\pm$\,#2}}

\begin{table*}[!t]
\centering
\captionsetup{skip=2pt}

\caption{\textbf{NAVSIM v1 and v2 open-loop results.}
C: camera; L: LiDAR. Higher is better for all metrics.
"\na" denotes unreported results.}
\label{tab:navsim_all}
\scriptsize
\renewcommand{\arraystretch}{0.96}
\gptablesetup\pmvsetup
\resizebox{\textwidth}{!}{%
\begin{tabular}{l c cccccc cccccccccc}
\toprule
& &
\multicolumn{6}{c}{\textbf{NAVSIM v1}} &
\multicolumn{10}{c}{\textbf{NAVSIM v2}} \\
\arrayrulecolor{gprule}\cmidrule(lr){3-8}\cmidrule(lr){9-18}\arrayrulecolor{gpink}
\textbf{Method} & \textbf{Input}
& NC & DAC & TTC & Comf. & EP & \textbf{PDMS}
& NC & DAC & DDC & TLC & EP & TTC & LK & HC & EC & \textbf{EPDMS}$^{[a]}$ \\
\gpmidrule
\grp{18}{IL-based Methods}\\
UniAD~\cite{hu2023planning}~\papersource{CVPR'23} & C
& 97.8 & 91.9 & 92.9 & 100 & 78.8 & 83.4
& \na & \na & \na & \na & \na & \na & \na & \na & \na & \na \\

TransFuser~\cite{chitta2022transfuser}~\papersource{TPAMI'23} & C+L
& 97.7 & 92.8 & 92.8 & 100 & 79.2 & 84.0
& \na & \na & \na & \na & \na & \na& \na & \na & \na & \na \\

LTF~\cite{dauner2024navsim}~\papersource{NeurIPS'24} & C
& 97.4 & 92.8 & 92.4 & 100 & 79.0 & 83.8
& 97.6 & 91.9 & 99.2 & 99.8 & 87.6 & 97.2 & 96.6 & 98.3 & 86.3 & 83.6 \\

Hydra-MDP~\cite{li2024hydra}~\papersource{CVPRW'24} & C+L
& 98.3 & 96.0 & 94.6 & 100 & 78.7 & 86.5
& \na& \na & \na & \na& \na & \na & \na & \na & \na & \na \\
DiffusionDrive~\cite{liao2025diffusiondrive}~\papersource{CVPR'25} & C+L
& 98.2 & 96.2 & 94.7 & 100 & 82.2 & 88.1
& 98.2 & 95.9 & 99.4 & 99.8 & 87.5 & 97.3& 96.8 & 98.3 & 87.7 & 84.5$^{[b]}$ \\

GoalFlow~\cite{xing2025goalflow}~\papersource{CVPR'25} & C+L
& 98.4 & 98.3 & 94.6 & 100 & 85.0 & 90.3
& \na & \na & \na & \na & \na & \na & \na & \na & \na & \na \\

SparseDriveV2~\cite{sun2026sparsedrivev2}~\papersource{ECCV'26} & C
& 98.5 & 98.4 & 95.0 & 99.9 & 88.6 & 92.0
& 98.1 & 98.1 & 99.6 & 99.8 & 91.1 & 97.3& 96.9 & 98.2 & 78.4 & 90.1 \\

FlowR2A~\cite{li2026flowr2a}~\papersource{NeurIPS'26} & C+L
& 98.8 & 98.0 & 96.0 & 100 & 90.1 & 92.8
& 98.9& 98.1 & 99.1 & 99.7 & 91.5 & 98.5& 95.0 & 98.3 & 65.2 & 88.9 \\
DrivoR~\cite{kirby2026driving}~\papersource{CVPR'26} & C
& 98.9 & 98.3 & 96.2 & 100 & 89.1 & 93.1
& \na & \na & \na & \na & \na & \na& \na & \na & \na & \na \\
ChainFlow-VLA~\cite{wang2026chainflow}~\papersource{NeurIPS'26} & C
& 98.8 & 98.6 & 96.1 & 100 & 90.8 & 93.6
& \na & \na & \na & \na & \na & \na & \na & \na & \na & \na \\

DriveSuprim~\cite{yao2026drivesuprim}~\papersource{AAAI'26} & C
& 98.6 & 98.6 & 95.5 & 100 & 91.3 &93.5
& \na & \na & \na & \na & \na & \na & \na & \na & \na & \na \\

RAP-DINO \cite{feng2026rap}~\papersource{ICLR'26} & C
& 99.1 & 98.9 & 96.7 & 100 & 90.3 & 93.8
& \na & \na & \na & \na & \na & \na & \na & \na & \na & \na \\

GaussianFusion \cite{liu2026gaussianfusion}~\papersource{NeurIPS'25} & C+L
& 98.7 & 98.1 & 95.7 & \na & 88.2 & 92.0
& \na & \na & \na & \na & \na & \na & \na & \na & \na & \na\\

\grp{18}{RLFT-based Methods}\\

DiffusionDriveV2~\cite{zou2025diffusiondrivev2}~\papersource{arXiv'25} & C+L
& 98.3 & 97.9 & 94.8 & 99.9 & 87.5 &91.2
& 97.7 & 96.6 & 99.2 & 99.8 & 88.9 & 97.2 & 96.0 & 97.8 & 91.0 & 87.5 \\

\grp{18}{World-Model-based Methods}\\

WoTE~\cite{li2025end}~\papersource{ICCV'25} & C+L
& 98.5 & 96.8 & 94.9 & 99.9 & 81.9 & 88.3
& 98.5 & 96.8 & 98.8 & 99.8 & 86.1 & 97.9& 95.5 & 98.3 & 82.9 & 87.7$^{[b]}$ \\

DriveVLA-W0~\cite{li2026drivevla}~\papersource{ICLR'26} & C
& 99.3 & 97.4 & 97.0 & 99.9 & 88.3 & 93.0
& \na & \na & \na & \na & \na & \na & \na & \na & \na & \na \\

DriveDreamer-Policy~\cite{zhou2026drivedreamer}~\papersource{NeurIPS'26} & C
& 98.4 & 97.1 & 95.1 & 100 & 83.5 & 89.2
& 98.4 & 97.1 & 99.5 & 99.9 & 87.9 & 97.7 & 97.6 & 98.3 & 79.4 & 88.7 \\
World4Drive~\cite{zheng2025world4drive}~\papersource{ICCV'25} & C
& 97.4 & 94.3 & 92.8 & 100 & 79.9 & 85.1
& \na & \na & \na & \na & \na & \na & \na & \na & \na & \na \\
RFWorld~\cite{wang2026trajectory}~\papersource{NeurIPS'26} & C+L
& 99.0 & 97.8 & 96.0 & 100 & 84.6 & 90.5
& \na & \na & \na & \na & \na & \na & \na & \na & \na & \na \\
SeerDrive~\cite{zhang2026future}~\papersource{NeurIPS'25} & C+L
& 98.8 & 98.6 & 95.8 & 100 & 84.2 & 90.7
& \na & \na & \na & \na & \na & \na & \na & \na & \na & \na \\

OWMDrive \cite{cheng2026owmdrive}~\papersource{IROS'26} & C+L
& 98.2 & 97.6 & 94.6 & 99.8 & 87.3 & 90.8
& \na & \na & \na & \na & \na & \na & \na & \na & \na & \na \\
GeoWorldAD \cite{zhang2026geoworldad}~\papersource{CoRL'26} & C
& 99.0 & 97.8 & 95.8 & 99.9 & 85.9 & 91.0
& 99.0 & 97.8 & 99.6 & 99.7 & 89.1 & 98.6 & 97.6 & 98.0 & 82.2 & 90.4\\
DriveFuture \cite{hong2026drivefuture}~\papersource{NeurIPS'26} & C
& 98.8 & 99.1 & 95.4 & 100 & 84.2 & 90.7
& 98.8 & 99.1 & 99.6 & 99.9 & 86.6 & 98.4 & 96.4 & 98.3 & 74.8 & 89.9 \\
CoWorld-VLA \cite{huang2026coworld}~\papersource{NeurIPS'26} & C
& 99.1 & 97.0 & 96.5 & 100 & 84.0 & 90.0
& 99.1 & 97.0 & 99.6 & 99.9 & 87.8 & 98.5 & 97.7 & 98.2 & 86.2 &90.0 \\

\gpmidrulec
\oursrow
\ours & C+L
& 97.9 & 98.8 & 94.4 & 100 & 93.4 & \best{93.9}
& 98.1 & 98.5 & 99.7 & 99.8 & 92.7 & 97.7 & 97.3 & 98.4 & 80.6 & \best{91.3} \\
\gpbottomrulec

\end{tabular}%
}

\vspace{0.5pt}
\parbox{\textwidth}{\scriptsize
$^{[a]}$ EPDMS scores are computed using the corrected official implementation; see the official repository of~\cite{Cao2025CORL} for details.~~~~
$^{[b]}$ The results are reported in CoWorld-VLA \cite{huang2026coworld}}.

\arrayrulecolor{black}
\end{table*}

\begin{table*}[!t]
\centering
\captionsetup{skip=1pt}
\caption{\textbf{NavSafe-$\infty$ closed-loop results.}
Mean$\pm$std over three seeds. C: camera; L: LiDAR. Higher is better for all metrics.}
\label{tab:navsafe_leaderboard}
\scriptsize
\setlength{\tabcolsep}{3.0pt}
\renewcommand{\arraystretch}{0.96}
\gptablesetup\pmvsetup
\begin{tabularx}{\textwidth}{lc *{8}{Y}}
\toprule
& & \multicolumn{4}{c}{\textbf{Closed-loop metrics}}
& \multicolumn{4}{c}{\textbf{Closed-loop ability scores}} \\
\arrayrulecolor{gprule}\cmidrule(lr){3-6}\cmidrule(lr){7-10}\arrayrulecolor{gpink}
\textbf{Method} &\textbf{Input} & DS & SR & DE & Comf. & TC & VRUC & TV & TI \\
\grp{10}{Human Driver Reference} \\
Human Driver& -
& \pmv{100.00}{0.00} & \pmv{100.00}{0.00} & \pmv{316.52}{0.42} & \pmv{75.15}{1.89}
& \pmv{100.00}{0.00} & \pmv{100.00}{0.00} & \pmv{100.00}{0.00} & \pmv{100.00}{0.00} \\
\grp{10}{IL-based Methods} \\
LTF~\cite{dauner2024navsim}~\papersource{NeurIPS'24}& C
& \pmv{53.04}{1.92} & \pmv{27.74}{1.76} & \pmv{163.71}{0.11} & \pmv{\best{97.81}}{0.15}
& \pmv{31.67}{0.58} & \pmv{25.00}{7.50} & \pmv{28.48}{1.89} & \pmv{15.56}{1.92} \\
DiffusionDrive~\cite{liao2025diffusiondrive}~\papersource{CVPR'25} & C+L
& \pmv{44.77}{0.75} & \pmv{20.95}{0.55} & \pmv{165.08}{1.84} & \pmv{97.68}{0.56}
& \pmv{21.33}{1.15} & \pmv{11.67}{1.44} & \pmv{23.64}{0.00} & \pmv{22.22}{1.92} \\
DrivoR~\cite{kirby2026driving}~\papersource{CVPR'26} & C
& \pmv{64.74}{1.60} & \pmv{50.71}{0.71} & \pmv{188.02}{1.07} & \pmv{87.92}{1.25}
& \pmv{58.67}{2.52} & \pmv{31.67}{5.77} & \pmv{52.42}{2.62} & \pmv{43.33}{0.00} \\
RAP~\cite{feng2026rap}~\papersource{ICLR'26} & C
& \pmv{47.70}{0.66} & \pmv{27.26}{0.41} & \pmv{220.78}{3.77} & \pmv{48.38}{0.60}
& \pmv{32.33}{1.15} & \pmv{14.17}{6.29} & \pmv{28.79}{0.52} & \pmv{22.22}{3.85} \\
SparseDriveV2~\cite{sun2026sparsedrivev2}~\papersource{ECCV'26} & C
& \pmv{65.26}{1.72} & \pmv{48.81}{3.04} & \pmv{167.99}{1.01} & \pmv{93.41}{0.43}
& \pmv{54.00}{0.00} & \pmv{43.33}{8.04} & \pmv{48.18}{4.17} & \pmv{41.11}{3.85} \\
GTRS-Dense--V2-99~\cite{li2025generalized}~\papersource{arXiv'25}&C
& \pmv{64.27}{0.76} & \pmv{49.52}{1.15} & \pmv{163.88}{0.87} & \pmv{95.90}{0.63}
& \pmv{52.00}{1.73} & \pmv{40.00}{2.50} & \pmv{54.24}{0.52} & \pmv{36.67}{0.00} \\
ReCogDrive--2B--IL~\cite{xiong2026recogdrive}~\papersource{ICLR'26}&C
& \pmv{48.98}{0.95} & \pmv{28.21}{1.43} & \pmv{166.94}{3.15} & \pmv{97.58}{0.11}
& \pmv{30.00}{1.00} & \pmv{16.67}{3.82} & \pmv{31.21}{0.52} & \pmv{26.67}{3.33} \\
MTDrive--SFT~\cite{li2026mtdrive}~\papersource{arXiv'26}&C
& \pmv{48.78}{0.88} & \pmv{31.79}{1.43} & \pmv{173.77}{0.76} & \pmv{94.51}{1.25}
& \pmv{30.33}{1.15} & \pmv{15.00}{6.61} & \pmv{35.76}{1.39} & \pmv{44.44}{1.92} \\
\grp{10}{RLFT-based Methods} \\
ReCogDrive--2B--RL~\cite{xiong2026recogdrive}~\papersource{ICLR'26}&C
& \pmv{53.64}{1.42} & \pmv{30.95}{2.06} & \pmv{173.96}{1.90} & \pmv{85.10}{0.49}
& \pmv{35.33}{2.31} & \pmv{18.33}{6.29} & \pmv{32.42}{1.39} & \pmv{27.78}{5.09} \\
MTDrive--mtGRPO~\cite{li2026mtdrive}~\papersource{arXiv'26}&C
& \pmv{55.86}{0.50} & \pmv{40.60}{0.90} & \pmv{\best{277.62}}{3.17} & \pmv{93.94}{0.41}
& \pmv{40.33}{2.89} & \pmv{16.67}{1.44} & \pmv{46.36}{0.91} & \pmv{52.22}{3.85} \\
AutoVLA~\cite{zhou2026autovla}~\papersource{NeurIPS'25}&C
& \pmv{51.05}{0.80} & \pmv{29.52}{2.43} & \pmv{186.02}{0.58} & \pmv{65.37}{0.47}
& \pmv{33.00}{2.65} & \pmv{15.00}{4.33} & \pmv{29.70}{2.92} & \pmv{36.67}{8.82} \\
\grp{10}{World-Model-based Methods} \\
SimWAM~\cite{zhao2026simwam}~\papersource{arXiv'26}&C
& \pmv{57.53}{2.72} & \pmv{37.50}{1.56} & \pmv{160.54}{1.64} & \pmv{97.19}{0.27}
& \pmv{41.33}{0.58} & \pmv{26.67}{7.22} & \pmv{40.61}{0.52} & \pmv{27.78}{5.09} \\
\oursrow
\ours &C+L
& \pmv{\best{71.92}}{1.18} & \pmv{\best{57.71}}{1.79} & \pmv{203.90}{5.25} & \pmv{93.53}{1.15}
& \pmv{\best{59.19}}{3.17} & \pmv{\best{50.83}}{2.89} & \pmv{\best{60.00}}{2.73} & \pmv{\best{53.33}}{6.67} \\
\gpbottomrulec
\end{tabularx}
\vspace{-4pt}
\arrayrulecolor{black}
\end{table*}

\paragraph{Fitting LSP.}
The LSP objective is
\begin{equation}
\mathcal{L}_{\mathrm{proxy}}=
\mathbb{E}_{(\nu,\tau,\mathbf{s})\sim\mathcal{B}}
\sum_{m\in\mathcal{M}}
\mathrm{BCE}\big(\hat{s}_m(\tau,\mathcal{Z}_{\nu}),s_m\big),
\label{eq:metric_supervision}
\end{equation}
where $\mathcal{Z}_{\nu}$ is the scene memory of scene $\nu$ and $\mathrm{BCE}$ is binary cross-entropy with targets in $[0,1]$. Inputs contain actual GSF predictions, not future teacher tokens, while targets come from simulator evaluation against the logged future. This pairing trains LSP to relate imperfect scene representations to planning utility using the same forecasting model at training and inference. $\mathcal{L}_{\mathrm{proxy}}$ then updates LSP and $\mathcal{E}_{\eta}$, and the auxiliary detection loss updates PTG and $\mathcal{E}_{\eta}$.

\paragraph{Updating PTG.}
PTG is updated through the LSP score of its nominal plan $\tau_{\theta}=\mathrm{Roll}\big(\mathcal{U}(\pi_{\theta}(\mathcal{Z}_{\nu}));v_0\big)$:
\begin{equation}
\begin{aligned}
\mathcal{L}_{\mathrm{gen}}
 ={}&-\lambda_S\hat{S}_{\xi}(\tau_{\theta},\mathcal{Z}_{\nu})
      +\lambda_{\mathrm{bc}}\|\tau_{\theta}-\tau_{\nu}^{+}\|_1,\\
\tau_{\nu}^{+}
 ={}&\arg\max_{\tau\in\mathcal{B}_{\nu}} S_{\nu}(\tau),
\end{aligned}
\label{eq:policy_improvement}
\end{equation}
where $\lambda_S,\lambda_{\mathrm{bc}}\geq0$ weight proxy utility and behavior cloning, respectively, and $\tau_{\nu}^{+}$ is the highest-scoring buffered trajectory for scene $\nu$. $\mathcal{L}_{\mathrm{gen}}$ is differentiated with respect to $\theta$ only: the LSP parameters are held fixed, and the scene memory is treated as a constant both as the input of PTG and as the context of LSP. The learned planning utility guides PTG through gradients of the waypoint encoding, relative-position bias, and kinematic rollout. The behavior-cloning term encourages proximity to the highest-scoring buffered trajectory, with $\lambda_{\mathrm{bc}}$ decaying over rounds.

\begin{figure*}[t]
    \centering
    \includegraphics[width=1\linewidth]{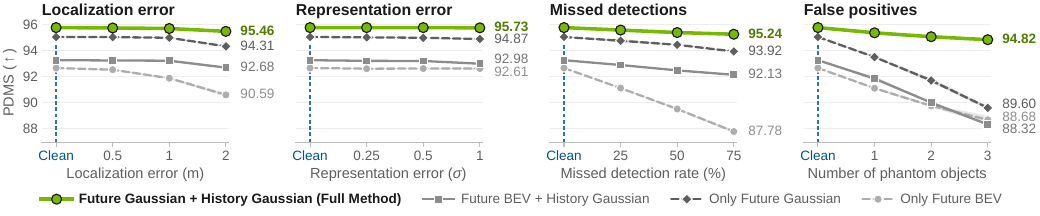}
    \caption{\textbf{Candidate selection under controlled prediction errors.}
Future tokens are extracted from logged future sensor frames by the frozen encoder. We perturb vehicle and pedestrian representations with localization error, representation error, missed detections, or false positives, one error type at a time. All variants select from the same 64 candidates. Curves report mean NAVSIM v1 \texttt{navtest} PDMS over three seeds. Rightmost labels show the most severe level.}
    \label{fig:robustness_perturb}
\end{figure*}

\begin{figure}[t]
    \centering
    \includegraphics[width=\linewidth]{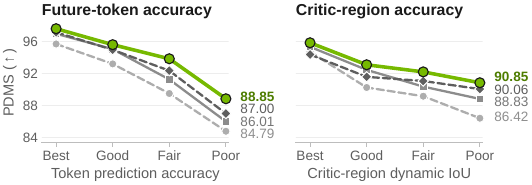}
    \caption{\textbf{Planning across forecast-accuracy levels.}
    Unlike Fig.~\ref{fig:robustness_perturb}, we use the actual future predictions generated by GSF rather than artificially injected errors.
    We divide the navtest scenes into four equal-size groups, from Best to Poor, based on prediction accuracy measured by Gaussian token latent features (left) and dynamic-object IoU within the critic region (right). All variants are evaluated on the same scene groups. Colors and markers follow Fig.~\ref{fig:robustness_perturb}.}
    \label{fig:robustness_quality}

\end{figure}

\begin{figure*}[t]
    \centering
    \includegraphics[width=1\linewidth]{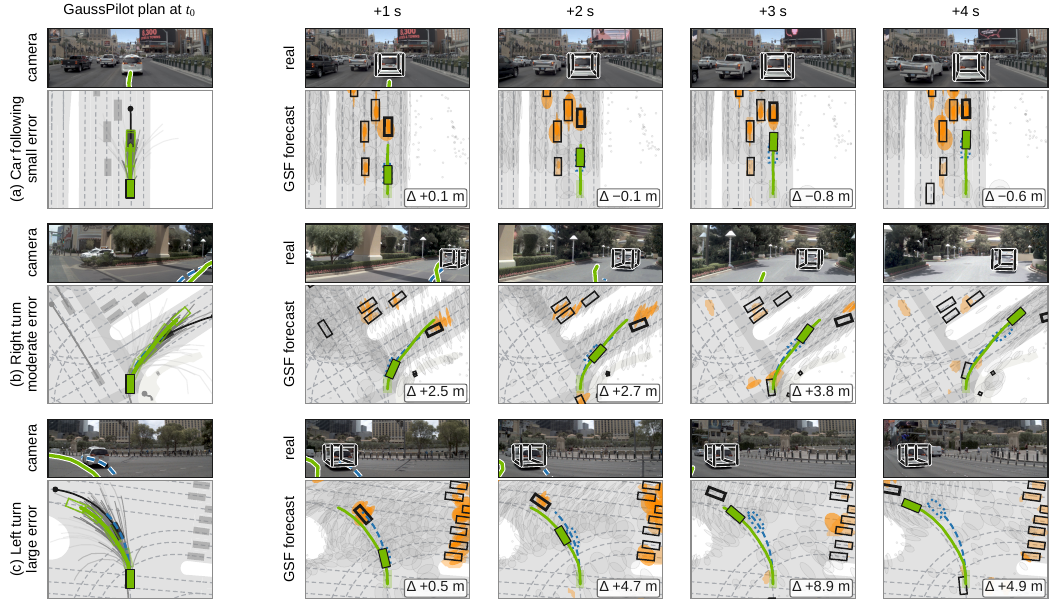}
    \captionsetup{skip=2pt}
    \caption{\textbf{Visual analysis.}
Each example shows the plan at $t_0$ and logged camera frames with predicted BEVs over the next 4\,s. Green and blue denote the selected plan and recorded human trajectory. Thin green curves at $t_0$ show candidates. Orange Gaussians decode as vehicles, and black boxes denote ground truth agents. $\Delta$ is the highlighted vehicle's longitudinal prediction error. Positive values indicate predictions ahead of ground truth. Future images and occupancy decoding are used only for visualization.}
    \label{fig:qualitative}
\vspace{-8pt}
\end{figure*}

\section{Experiments}
\label{sec:experiments}
\subsection{Setup}
\paragraph{Benchmarks and metrics.}
We train on NAVSIM \texttt{navtrain} and evaluate on \texttt{navtest}, using PDMS and EPDMS from the v1 and v2 metric suites~\cite{dauner2024navsim,Cao2025CORL}. Closed-loop evaluation uses NavSafe-$\infty$~\cite{bao2026navsafe}, with 280 scenarios across 28 safety event types. In NavSafe-$\infty$, we report driving score, success rate, driving efficiency, comfort, and four category-level ability scores over three seeds.

\paragraph{Implementation and training.}
The frozen Gaussian encoder~\cite{liu2026gaussianfusion} processes images from three front cameras and LiDAR point clouds. GSF predicts eight future Gaussian representations over 4\,s from four observations spanning 1.5\,s. GSF is trained for 8 epochs with frozen-encoder targets. PTG receives 3 imitation-learning (IL) epochs followed by 20 planner-training rounds. NAVSIM's PDM scorer supervises LSP, which guides PTG optimization with behavior-cloning regularization. 

\subsection{Quantitative results}

\paragraph{NAVSIM.}
In Table~\ref{tab:navsim_all}, the full model reaches 93.9 PDMS and 91.3 EPDMS. The final PDMS exceeds RAP-DINO~\cite{feng2026rap}, the second best model in v1, by 0.1. EPDMS exceeds GeoWorldAD by 0.9. It is worth highlighting that the final PDMS exceeds GaussianFusion by 1.9,  as our GaussPilot borrows its Gaussian encoder. This implies that our design can enhance Gaussian-based planners by leveraging future prediction.

\paragraph{NavSafe-$\infty$.}
GaussPilot also runs on NavSafe-$\infty$ to evaluate its closed-loop performance.
In Table~\ref{tab:navsafe_leaderboard}, GaussPilot achieves $71.92\pm1.18$ DS and $57.71\pm1.79\%$ SR, both of which are the highest among comparable policies. It also achieves the highest scores in all four closed-loop abilities, demonstrating leading closed-loop performance. 

\begin{table}[t]
\centering
\caption{\textbf{Component ablation.}
When PTG is removed, we evaluate three alternative trajectory generation strategies.
$\Delta$ denotes the PDMS difference relative to the full model.}
\label{tab:component_ablation}
\scriptsize
\setlength{\tabcolsep}{2.5pt}
\renewcommand{\arraystretch}{0.98}
\gptablesetup

\begin{tabularx}{\columnwidth}{
*{3}{>{\centering\arraybackslash}p{0.09\columnwidth}}
X
c
c}
\toprule
\textbf{GSF} &
\textbf{PTG} &
\textbf{LSP} &
\textbf{Replacement / Setting} &
\textbf{PDMS} $\uparrow$ &
$\boldsymbol{\Delta}$ \\
\gpmidrulec
\oursrow
\yes & \yes & \yes
& Full Model
& \best{93.9} & -- \\
\no & \yes & \yes
& w/o Gaussian futures
& 92.3 & -1.6 \\
\yes & \yes & \no
& w/o prediction-guided training
& 87.0 & -6.9 \\
\gpmidrule
\yes & \no & \yes
& Imitation Planner$^{[c]}$
& 91.1 & -2.8 \\
\yes & \no & \yes
& GaussianFusion Proposal$^{[d]}$
& 91.0 & -2.9 \\
\yes & \no & \yes
& LSP-Optimized Planner$^{[e]}$
& 90.9 & -3.0 \\
\bottomrule
\end{tabularx}
\vspace{1pt}
\parbox{\columnwidth}{\scriptsize\raggedright
$^{[c]}$~\textbf{Imitation Planner}: an imitation-only PTG plus 63 perturbations\\
$^{[d]}$~\textbf{GaussianFusion Proposal}: original 64 proposals from GaussianFusion~\cite{liu2026gaussianfusion}\\
$^{[e]}$~\textbf{LSP-Optimized Planner}: zero-initialized trajectories refined by gradient ascent on the LSP score.}
\arrayrulecolor{black}
\end{table}

\subsection{Robustness}
We compare four scoring variants that use Gaussian or BEV future representations, with or without historical Gaussian tokens. For a fair comparison, BEV features are constructed from the same future Gaussian tokens, and all variants evaluate the same set of 64 candidate trajectories.
We investigate GaussPilot's robustness to imperfect predictions through controlled perturbations, naturally occurring forecast errors, and qualitative examples, respectively.

\paragraph{Controlled perturbations.}
Fig.~\ref{fig:robustness_perturb} shows that GaussPilot consistently maintains the highest PDMS across all error types and severity levels tested. Historical evidence is particularly beneficial under false positives. With the most severe perturbations, the full model achieves 94.82 PDMS, compared with 89.60 for future-only Gaussian querying. Gaussian querying also outperforms the BEV-based alternative when both retain historical observations, shown by 95.24 \vs 92.13 PDMS at a 75\% missed-detection rate.
The results support the contributions of historical evidence and the Gaussian querying to robust candidate selection.

\paragraph{Natural forecast errors.}
GaussPilot's advantage persists with actual GSF predictions as shown in Fig.~\ref{fig:robustness_quality}. GaussPilot achieves the highest PDMS across all forecast-quality groups under both accuracy measures. Even in the poorest-quality groups, it exceeds the strongest alternative by 1.85 and 0.79 PDMS, respectively.
The results highlight querying Gaussian futures can effectively support robust planning despite imperfect future predictions.

\paragraph {Qualitative analysis.}
Figure~\ref{fig:qualitative} demonstrates GaussPilot's robustness against small, moderate, and large errors by showing car following and turning. Forecast errors are small in the first example but reach 8.9\,m in the final left-turn example. Despite the large error, the selected plan still follows the turn safely without colliding with the front vehicle. Together, these results support GaussPilot’s robustness to imperfect future predictions through joint access to observed and predicted Gaussian representations.

\subsection{Ablation studies}
Table~\ref{tab:component_ablation} shows that removing GSF reduces PDMS from 93.9 to 92.3, while removing LSP yields 87.0. This highlights the importance of a risk-aware LSP when choosing a trajectory.
Replacing PTG with an imitation planner, GaussianFusion proposals, or direct LSP-based optimization achieves 91.1, 91.0, and 90.9, respectively. These results validate the complementary contributions of future prediction, candidate generation, and trajectory evaluation.

\section{Conclusion}

We presented GaussPilot, a planning framework that combines observed
Gaussian representations with a shared forecast of future scene features
and geometry. Candidate trajectories query this memory through full
spatiotemporal attention, and simulator-supervised trajectory evaluation
guides both generator optimization and candidate selection. The final
model achieves top-ranking performance among the compared methods on both open- and closed-loop benchmarks. GaussPilot supports planning directly from Gaussian scene forecasts without decoding future occupancy maps. Its reliability remains dependent on the forecast and learned evaluator.

\paragraph{Limitations.}
Although GaussPilot achieves strong overall planning scores, it relies on the reward learned by LSP, and we observe that optimization continuously balances different sub-metrics to improve the overall objective, \eg trading off collision-related metrics against ego progress. This suggests that a single fixed reward may not fully capture the diverse driving objectives required across different scenarios. A promising future direction is to move toward an agentic, multi-model framework, where specialized models or policies can be orchestrated under different driving modes and objectives while retaining an end-to-end decision pipeline.

{
    \small
    \bibliographystyle{ieeenat_fullname}
    \bibliography{main}
}

\clearpage
\appendix
\maketitlesupplementary
\raggedbottom
\captionsetup{hypcap=false}
\renewcommand{\dbltopfraction}{0.85}
\renewcommand{\topfraction}{0.85}
\renewcommand{\textfraction}{0.1}
\renewcommand{\dblfloatpagefraction}{0.7}
\providecommand{\GPfig}{supp_fig}
\setcounter{section}{0}
\setcounter{figure}{0}
\setcounter{table}{0}
\setcounter{equation}{0}
\renewcommand{\thefigure}{S\arabic{figure}}
\renewcommand{\thetable}{S\arabic{table}}
\renewcommand{\theequation}{S\arabic{equation}}
\providecommand{\theHsection}{}
\providecommand{\theHfigure}{}
\providecommand{\theHtable}{}
\providecommand{\theHequation}{}
\renewcommand{\theHsection}{gpsupp.\arabic{section}}
\renewcommand{\theHfigure}{gpsupp.\arabic{figure}}
\renewcommand{\theHtable}{gpsupp.\arabic{table}}
\renewcommand{\theHequation}{gpsupp.\arabic{equation}}
\newcommand{\GPcontentsline}[2]{\noindent\hyperref[#1]{\ref*{#1}.\enspace #2\nobreak\dotfill\pageref*{#1}}\par}

\begingroup
\ifdefined\nolinenumbers\nolinenumbers\fi
\section*{Contents}
\noindent\makebox[\columnwidth][l]{%
  \begin{minipage}[t]{.48\textwidth}\small
    \GPcontentsline{gps:symbols}{List of symbols}
    \GPcontentsline{gps:implementation}{Implementation details}
    \GPcontentsline{gps:analysis}{Theoretical analysis: scoring with an imperfect forecast}
    \GPcontentsline{gps:evidence}{What LSP reads from the scene memory}

  \end{minipage}\hspace{.04\textwidth}%
  \begin{minipage}[t]{.48\textwidth}\small
  \GPcontentsline{gps:forecast}{Accuracy of the GSF forecast}
    \GPcontentsline{gps:controlled}{Controlled forecast errors}
    \GPcontentsline{gps:qualitative}{Additional qualitative results}
    \GPcontentsline{gps:failure}{Failure case analysis}
  \end{minipage}}\par

\section{List of symbols}\label{gps:symbols}
\noindent\makebox[\columnwidth][l]{%
\begin{minipage}{\textwidth}
\fontsize{8.5}{10}\selectfont
\setlength{\tabcolsep}{0pt}
\renewcommand{\arraystretch}{1.02}
\newcommand{\GPsymbolgroup}[1]{\multicolumn{3}{@{}l}{\textbf{#1}}\\}
\begin{tabular*}{\linewidth}{@{}p{.225\linewidth}@{\extracolsep{\fill}}p{.57\linewidth}p{.175\linewidth}@{}}
\toprule
\textbf{Symbol} & \textbf{Definition} & \textbf{Section in the main paper}\\
\midrule
\GPsymbolgroup{Observations and Gaussian forecasting}
$t,\,i,\,j,\,\Delta t$ & Current frame, frame index, future step, and frame interval ($0.5$\,s). & \S\,3, \S\,3.1\\
$N_p,\,N_f,\,T$ & Preceding frames (3), forecast frames (8), and trajectory steps (8). & \S\,3, \S\,4.1\\
$o_{t-N_p:t},\,s_t,\,v_0,\,\mathcal H_t$ & Sensor history, current ego status, current speed, and GSF input. & \S\,3, Eq.~(1)\\
$\phi,\,\eta,\,\theta,\,\xi$ & Parameters of GSF, the memory embedding $\mathcal E_\eta$, PTG, and LSP. & \S\,3, Eq.~(1)\\
$\mathcal G_i,\,\hat{\mathcal G}_{t+1:t+N_f}$ & Gaussian tokens at frame $i$ and tokens predicted for the future frames. & \S\,3, Eq.~(1), \S\,3.1\\
$n,\,N,\,N_q,\,L$ & Slot index, slots per frame (1,024), track queries (128), and GSF blocks (12). & \S\,3.1\\
$f_{i,n},\,a_{i,n}=(\mu_{i,n},g_{i,n})$ & Slot feature and geometry (center $\mu$, log-scales and unit heading $g$). & \S\,3.1, Eq.~(2)\\
$\hat f,\,\hat a,\,\Delta f,\,\Delta a,\,\oplus$ & Predicted feature and geometry, followed by their residual updates. $\oplus$ updates the center and log-scales and normalizes the heading. & \S\,3.1, Eq.~(2)\\
$\mathcal L_{\rm GSF},\,\ell_f,\,\ell_a,\,\lambda_{\rm trk},\,\mathcal L_{\rm trk}$ & GSF objective, feature loss, geometry loss, track loss weight, and track loss. & \S\,3.1, Eq.~(3)\\
\midrule
\GPsymbolgroup{Scene memory and candidate trajectories}
$\mathcal I_h,\,\mathcal I_f,\,\mathcal I,\,\delta_i$ & Indices of observed and future frames, their union, and relative time $(i-t)\Delta t$. & \S\,3.1, Eq.~(4)\\
$\bar f_{i,n},\,\bar a_{i,n},\,z_{i,n},\,z_{\rm ego}$ & Input feature and geometry, embedded slot token, and ego-status token. & \S\,3.1, Eq.~(4)\\
$\operatorname{Proj}_\eta,\,\chi_n,\,h_{i,n}$ & Feature projection, slot-type embedding, and geometry embedding. & \S\,3.1, Eq.~(4)\\
$\rho,\,\gamma,\,\gamma_{\rm time}$ & Geometry MLP and sinusoidal encodings for geometry and time. & \S\,3.1, Eq.~(4)\\
$\mathcal Z,\,N_Z,\,D$ & Shared scene memory, number of tokens (12,289), and token width (256). & \S\,3.1, Eq.~(4)\\
$\tau,\,p_j=(x_j,y_j,\psi_j)$ & Ego trajectory and waypoint position and heading in the current ego frame. & \S\,3, before Eq.~(1)\\
$k,\,K,\,\tau_k,\,\hat\tau$ & Candidate index, count (64 at inference), candidate plan, and selected plan. & \S\,3, Eq.~(1)\\
$\pi_\theta,\,c_\theta,\,c^{(k)},\,\epsilon_k,\,\sigma_k$ & Control predictor, nominal and perturbed controls, perturbation, and scale. & \S\,3.2, Eq.~(5)\\
$\mathcal U,\,u_j=(\alpha_j,\kappa_j),\,\operatorname{Roll}$ & Control map, acceleration and curvature at each step, and kinematic rollout. & \S\,3.2, Eq.~(5)\\
\midrule
\GPsymbolgroup{Trajectory scoring and training}
$q_j,\,q_0,\,\omega$ & Waypoint query, trajectory summary query, and MLP for the waypoint pose. & \S\,3.3, Eq.~(6)\\
$\widetilde{\mathcal Z},\,\tilde z_{i,n}$ & Contextualized scene memory and its token for slot $n$ at frame $i$. & \S\,3.3, Eq.~(7)\\
$e_{j,(i,n)},\,W_Q,\,W_K,\,d$ & Waypoint-to-slot attention logit, query and key projections, and per-head width. & \S\,3.3, Eq.~(7)\\
$p_j^{xy},\,R(\psi_j),\,b$ & Planar waypoint position, heading rotation, and per-head spatial bias. & \S\,3.3, Eq.~(7)\\
$m,\,\mathcal M,\,\hat{\mathbf s},\,\hat s_m$ & Metric index, metric set, predicted sub-scores, and the sub-score for $m$. & \S\,3.3, Eq.~(8)\\
$\Phi,\,\hat S_\xi(\tau,\mathcal Z)$ & Benchmark aggregation rule and the resulting LSP score for $\tau$. & \S\,3.3, Eq.~(8)\\
$\nu,\,\mathcal B,\,\mathcal B_\nu,\,\mathcal Z_\nu$ & Scene index, candidate buffer, candidates for scene $\nu$, and its scene memory. & \S\,3.4, Eqs.~(9), (10)\\
$\mathbf s,\,s_m,\,S_\nu(\tau)$ & Simulator sub-scores, the sub-score for metric $m$, and aggregate score of $\tau$ in scene $\nu$. & \S\,3.4, Eqs.~(9), (10)\\
$\mathcal L_{\rm proxy}$ & LSP binary cross-entropy loss on simulator sub-scores. & \S\,3.4, Eq.~(9)\\
$\tau_\theta,\,\tau_\nu^+$ & Nominal PTG trajectory and highest-scoring buffered trajectory for scene $\nu$. & \S\,3.4, Eq.~(10)\\
$\mathcal L_{\rm gen},\,\lambda_S,\,\lambda_{\rm bc}$ & PTG objective and its weights on predicted utility and behavior cloning. & \S\,3.4, Eq.~(10)\\
\midrule
\GPsymbolgroup{Benchmark metrics and inputs}
PDMS, EPDMS & NAVSIM v1 planning score and its extended version in NAVSIM v2. & \S\,4.1, Table~1\\
NC, DAC, TTC, Comf., EP & No at-fault collisions, drivable-area compliance, time to collision, comfort, and ego progress. & \S\,4.2, Table~1\\
EC & Extended comfort in NAVSIM v2. & \S\,4.2, Table~1\\
C, L (inputs) & Camera and LiDAR inputs in the benchmark tables. & \S\,4.2, Tables~1, 2\\
DS, SR & NavSafe-$\infty$ driving score and success rate. & \S\,4.1, Table~2\\
\bottomrule
\end{tabular*}
\end{minipage}}\par
\endgroup
\clearpage

\section{Implementation details}\label{gps:implementation}
\paragraph{Training data and forecast targets.}
We hold out 5\% of the \texttt{navtrain} drives and train GSF and the planner on the remaining 99,513 scenes. All scenes from a drive stay in the same split. At each of four observations spaced 0.5\,s apart, the frozen Gaussian encoder~\cite{liu2026gaussianfusion} takes images from three front cameras and LiDAR point clouds. GSF predicts the next eight frames in the current ego frame. During training, the same encoder extracts target tokens from logged future frames. We use logged future ego poses to express the target geometry in the current ego frame. At inference, all candidates share one GSF forecast computed from the observations.

\paragraph{Architecture (main paper, Secs.~3.1 to 3.3).}
Each frame contains 1024 tokens. GSF uses 12 spatiotemporal Transformer blocks with width 1,152 and eight heads. It also uses 128 auxiliary track queries. The loss in Eq.~(3) of the main paper supervises all slot features, the geometry of Gaussians, and tracks ($\lambda_{\mathrm{trk}}=0.01$). The center and shape terms in $\ell_a$ have weights of 0.05 and 0.1, respectively. The planner projects the tokens from all 12 frames to 256 dimensions and adds one ego-status token. PTG uses a three-layer decoder with one planning query and 30 auxiliary agent queries. LSP first updates the scene memory, then scores all candidates with the same memory using three decoder layers. The spatial bias in Eq.~(7) uses the centers of all Gaussians with geometry. It also uses the centers that the encoder provides for the 512 feature-only Gaussians in the current frame.

\paragraph{Optimization and inference (main paper, Sec.~3.4).}
We train GSF for eight epochs with Adam, a learning rate of $6.4\times10^{-4}$, and a batch size of 64. We freeze GSF and train PTG for three epochs with imitation learning. In each NAVSIM v1 training round, we collect simulator scores for the nominal plan and 15 perturbations per scene. We then train for two epochs. LSP learns from the candidates collected across rounds. It trains for one epoch before it starts guiding PTG. We use AdamW with a learning rate of $10^{-4}$ for LSP and the scene embedding, and $2\times10^{-5}$ for PTG. For round $r$, starting at zero, we set $\lambda_S=5$ and $\lambda_{\rm bc}=0.8^r$. At test time, LSP selects from 64 candidates. These include the nominal trajectory and 63 perturbations. The perturbation scales cycle through $0.03,0.06,0.10,0.15,0.25$. Each trajectory contains eight rear-axle poses spaced 0.5\,s apart.

\paragraph{Component ablation (main paper, Table~3).}
The \emph{w/o prediction-guided training} row (87.0 PDMS) removes LSP from both PTG training and candidate selection. The \emph{Imitation Planner} row (91.1) uses an imitation-trained PTG to generate the nominal trajectory and 63 perturbations. LSP ranks these candidates. The GaussianFusion Proposal and LSP-Optimized Planner rows also use LSP for selection.

\paragraph{NAVSIM evaluation and compute (main paper, Table~1).}
We train separate planners for NAVSIM v1~\cite{dauner2024navsim} and v2~\cite{Cao2025CORL} using the same frozen encoder and GSF, with 20 training rounds for v1 and 10 for v2. Evaluation is conducted on 12,146 \texttt{navtest} scenes. We report v1 PDMS with devkit 1.1.0 and one-stage v2 EPDMS with the corrected official scorer. For v2 extended comfort (EC), we compute the training target using the nominal plan from the previous frame within the same training round, masking undefined targets. The full model has 551.7 million parameters. At a batch size of one, evaluating the full model with 64 candidates costs at least 11.06 TFLOPs per scene. This estimate excludes the custom CUDA operations for deformable attention.

\paragraph{NavSafe-$\infty$ closed-loop evaluation (main paper, Table~2).}
We follow the published NavSafe-$\infty$ protocol~\cite{bao2026navsafe} (Appendix~D). Each episode starts with a short log replay, after which the benchmark requests a new plan every 0.5\,s. At each planning step, GSF forecasts from the latest observation history, PTG proposes trajectories for the next 4\,s, and LSP selects one. The benchmark controller tracks the selected plan in a 10\,Hz simulation until the next planning step. Eligible following vehicles react to the ego vehicle, and the simulator renders the next camera views from the updated ego and actor states, so each selected plan affects the next observation. Table~2 of the main paper reports the mean and the sample standard deviation of the per-seed scores. Episodes that fail for infrastructure reasons are excluded from the metrics.

\section{Theoretical analysis: scoring with an imperfect forecast}\label{gps:analysis}
\begin{table*}[t]
\centering\small
\setlength{\tabcolsep}{0pt}
\caption{\textbf{Additional symbols used in this supplement.} Sec.~\ref{gps:symbols} lists the symbols from the main paper.}\label{gps:newsymbols}
\begin{tabular*}{\linewidth}{@{}p{.225\linewidth}@{\extracolsep{\fill}}p{.62\linewidth}p{.125\linewidth}@{}}
\toprule
\textbf{Symbol} & \textbf{Definition} & \textbf{Defined in}\\
\midrule
$S^\star(\tau)$ & Reference score used to evaluate candidate trajectory $\tau$. & Eq.~(S2)\\
$w_{j,(i,n)},\,W_V$ & Attention weight that waypoint query $j$ assigns to slot $n$ in frame $i$, and the value projection. & Eq.~(S3)\\
$\bar z_j,\,\bar z_j^{h},\,\bar z_j^{f},\,\beta_j$ & Attention output for waypoint $j$, its observed and forecast components, and the total attention weight on the forecast frames. & Eqs.~(S3) and (S4)\\
$\zeta_e,\,\zeta_z,\,\Gamma_j$ & Maximum changes in a logit and a value under a forecast perturbation, and the largest distance from a value to $\bar z_j$. & Eq.~(S5)\\
$\mathbf x,\,\mathcal N_{i,n}(\mathbf x),\,\Sigma_{i,n},\,F_i$ & Bird's-eye-view location, Gaussian footprint at $\mathbf x$, covariance from $g_{i,n}$, and feature map obtained by splatting the Gaussians in frame $i$. & Eq.~(S6)\\
$\hat P(\mathbf x),\,P_{\rm veh}(\mathbf x),\,\lambda_+$ & Decoder score for a vehicle cell, the probability implied by that score, and the positive-class weight in the decoder loss ($\lambda_+=3$). & Eqs.~(S6) and (S7)\\
\bottomrule
\end{tabular*}
\end{table*}

The Gaussian Scene Forecaster (GSF) predicts future Gaussian tokens from the observed history frames. The Predictive Trajectory Generator (PTG) proposes trajectory candidates. The Latent Simulator Proxy (LSP) scores each trajectory candidate using both observed and predicted tokens. We describe how LSP learns from simulator scores and how forecast errors can influence waypoint queries. Sec.~\ref{gps:evidence} verifies the effects on \texttt{navtest}.

\paragraph{What LSP estimates.}
During training, we use a simulator, such as the NAVSIM simulator, to evaluate each candidate trajectory with its logged future. The simulator provides the target sub-scores for the supervision. LSP predicts the sub-scores for the same trajectory using the scene memory $\mathcal Z_\nu$, which includes the actual GSF forecast. The proxy loss $\mathcal L_{\rm proxy}$ in Eq.~(9) of the main paper uses binary cross-entropy to fit each predicted sub-score $\hat s_m$ to the corresponding simulator target $s_m$. For a target in $[0,1]$, the conditional mean minimizes the expected cross-entropy. The optimal prediction is:
\begin{equation}
\hat s_m^{\,\star}(\tau,\mathcal Z)=\mathbb E\big[\,s_m \,\big|\, \tau,\mathcal Z\,\big],
\label{gps:eq:mean}
\end{equation}
where the expectation is taken over logged futures conditioned on the trajectory and the scene memory. Forecast errors in training are part of this distribution. Eq.~\eqref{gps:eq:mean} establishes the conditional mean that the LSP learns to approximate during training.

\paragraph{Candidate selection.}
We can assume that the LSP score differs from the reference score by at most \(\epsilon\) for every candidate. Let $S^\star(\tau)$ be a reference score. For example, we can apply the benchmark rule $\Phi$ to the conditional mean sub-scores in Eq.~\eqref{gps:eq:mean}. Let $\hat\tau$ be the candidate in $\{\tau_k\}$ with the highest LSP score $\hat S_\xi(\tau_k,\mathcal Z)$. Then
\begin{equation}
\max_k S^\star(\tau_k)-S^\star(\hat\tau)\,\le\,2\max_k\big|\hat S_\xi(\tau_k,\mathcal Z)-S^\star(\tau_k)\big| .
\label{gps:eq:regret}
\end{equation}
\emph{Proof.} Let $\epsilon=\max_k|\hat S_\xi(\tau_k,\mathcal Z)-S^\star(\tau_k)|$. For the candidate with the highest reference score, the LSP score is at most $\epsilon$ below that reference. LSP assigns at least this score to its selected candidate $\hat\tau$. The reference score of $\hat\tau$ is at most $\epsilon$ below its LSP score. Therefore, the difference between the two reference scores is at most $2\epsilon$. \hfill$\square$

\noindent For a fixed candidate set, the gap in reference score is at most twice the largest LSP score error. The forecast affects this bound through the candidate scores.

\paragraph{How a waypoint query uses the scene memory.}
In each head of each LSP decoder layer, waypoint query $q_j$ attends to all $N_Z$ tokens in the contextualized memory. The logits $e_{j,(i,n)}$ from Eq.~(7) of the main paper give the following attention weights and output.
\begin{equation}
\begin{aligned}
w_{j,(i,n)}&=\frac{\exp\!\bigl(e_{j,(i,n)}\bigr)}{\sum_{(i',n')}\exp\!\bigl(e_{j,(i',n')}\bigr)},\\
\bar z_j&=\sum_{(i,n)} w_{j,(i,n)}\,W_V\tilde z_{i,n}.
\end{aligned}
\label{gps:eq:readout}
\end{equation}
Let $\beta_j=\sum_{i\in\mathcal I_f}\sum_n w_{j,(i,n)}$ be the total attention weight on the forecast frames. We can write the output as
\begin{equation}
\bar z_j=(1-\beta_j)\,\bar z_j^{h}+\beta_j\,\bar z_j^{f},
\label{gps:eq:fusion}
\end{equation}
where $\bar z_j^{h}$ is the mean of the values $W_V\tilde z_{i,n}$ from the observations ($i\in\mathcal I_h$) and ego-status token. The corresponding mean in the forecast frames ($i\in\mathcal I_f$) is $\bar z_j^{f}$. Additionally, each token position induces the spatial bias $b\big(R(\psi_j)^{\!\top}(\mu_{i,n}-p_j^{xy})\big)$ and the geometry embedding $h_{i,n}$ in the key. Waypoint $j$ can use any frame, including frames other than $t+j$. \Eg it can attend to a road user near the waypoint in a forecast frame. It can also use an observed frame where the road user was near the same location in history.

\paragraph{Effect of a forecast perturbation.}
How much can an error in the GSF forecast change what a waypoint reads? When we consider one waypoint $j$ and one attention head, the head reads a weighted average of token values. A forecast error can change the values themselves. It can also shift attention from one token to another.

Let $w_a$ be the attention weight of token $a$ and $v_a$ the value vector the head reads from it. For slot $n$ in frame $i$, this vector is $W_V\tilde z_{i,n}$. The original output is $\bar z_j=\sum_a w_a v_a$. Let $\mathcal F$ denote the forecast tokens. Their weights sum to $\beta_j$. We keep the query and the token set fixed. The logits and values of the observed tokens and the ego-status token stay fixed. For each forecast token, assume that its logit $e_a$ (its score before softmax) changes by at most $\zeta_e$ and its value vector changes by at most $\zeta_z$ in norm. Let $\Gamma_j=\max_a\lVert v_a-\bar z_j\rVert$ be the largest distance from an original value to the original output. A prime marks a quantity after the change. Then
\begin{equation}
\lVert\bar z_j'-\bar z_j\rVert\,\le\,\beta_j\,\exp(2\zeta_e)\big(\zeta_z+2\,\zeta_e\,\Gamma_j\big).
\label{gps:eq:bound}
\end{equation}
The simplest case is when only the values change. The attention weights then stay the same. If the forecast tokens receive 10\% of the attention, a change of at most $\zeta_z$ in each of their values changes the head output by at most $0.1\zeta_z$. When the weights also change, the second term accounts for the shift in attention.

\emph{Proof.} First consider how the weights change. Softmax multiplies each original weight by $r_a=\exp(e'_a-e_a)$ and divides by the same number $C=\sum_a w_a r_a$ so the new weights sum to one. Thus $w'_a=w_a r_a/C$. For the observed tokens and the ego-status token, $r_a=1$. Since $r_a\le\exp(\zeta_e)$ and $C\ge\exp(-\zeta_e)$, the new weights on the forecast sum to at most $\beta_j\exp(2\zeta_e)$. With these weights, changing the forecast values moves the output by at most $\beta_j\exp(2\zeta_e)\zeta_z$.

It remains to bound the effect of shifting attention among the original values. Since $|C-1|\le\sum_a w_a|r_a-1|$, the total change in the weights satisfies
\[
\sum_a|w'_a-w_a|
=\frac{\sum_a w_a|r_a-C|}{C}
\le\frac{2\sum_{a\in\mathcal F}w_a|r_a-1|}{C}.
\]
For each forecast token, $|r_a-1|\le\zeta_e\exp(\zeta_e)$. The total weight change is therefore at most $2\beta_j\exp(2\zeta_e)\zeta_e$. Because both sets of weights sum to one, the shift in output is $\sum_a(w'_a-w_a)(v_a-\bar z_j)$. Since $\lVert v_a-\bar z_j\rVert\le\Gamma_j$, this contribution is at most $\Gamma_j\sum_a|w'_a-w_a|$ in norm. Adding the two contributions gives Eq.~\eqref{gps:eq:bound}. \hfill$\square$

\noindent\emph{What the bound tells us.} For fixed $\zeta_e$, $\zeta_z$, and $\Gamma_j$, a head that gives less weight to the forecast has a smaller upper bound on its output change. The average over observed values stays fixed. Its share of the total attention can still change.

\noindent\emph{Small changes in position.} When a Gaussian center moves slightly, the spatial bias $b$ changes continuously because it uses bilinear interpolation. The feature and geometry embeddings are also continuous. With the same tokens, as a change in a Gaussian's center or feature tends to zero, the changes in its logit, value, and the head output also tend to zero. A thresholded raster cell can switch on or off as its value crosses the threshold.

\noindent\emph{Scope.} This result describes one head in one layer. In the full LSP, the memory encoder mixes observed and forecast tokens, and later layers use the outputs of earlier layers. Sec.~\ref{gps:sens} measures how the final LSP score changes when we perturb the forecast.

\section{What LSP reads from the scene memory}\label{gps:evidence}
We randomly sample 300 scenes from the \texttt{navtest}. We measure how much attention LSP gives the forecast frames, how the scores change under perturbations, and what vehicle information still remains in an imperfect forecast. For each scene, we let PTG generate the same 64 candidates used in Table~1 of the main paper. Then LSP selects one trajectory. The PDM simulator scores all 64 candidates. The selected trajectories achieve 94.7 PDMS on this sample and 93.9 on the full \texttt{navtest} set. On average, 28\% of the candidates in a scene score within 0.02 of the best candidate.

\begin{figure*}[t]
\centering
\includegraphics[width=\linewidth]{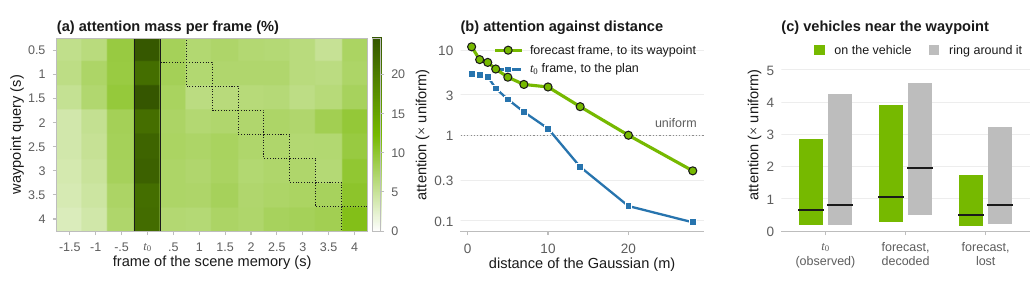}\\[3pt]
\includegraphics[width=\linewidth]{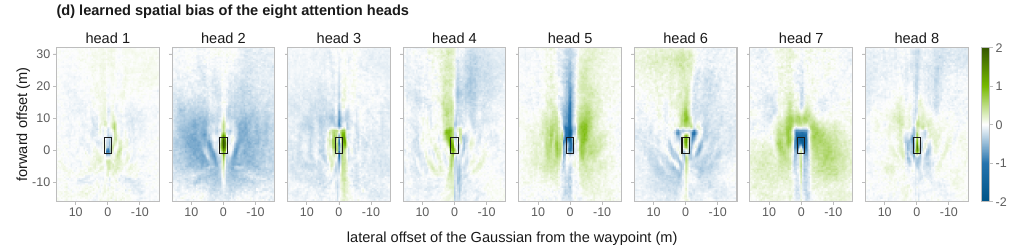}
\caption{\textbf{Attention of LSP waypoint queries on 300 random \texttt{navtest} scenes.} (a) Each row is a waypoint query ($+0.5$ to $+4$\,s), and each column is a frame of the scene memory ($t_0-1.5$\,s to $+4$\,s). Each cell gives the share of the query's attention on that frame (\%). Dotted cells mark the forecast frame at the waypoint time. The current frame $t_0$ receives the largest share of any single frame (23\%), but the eight forecast frames together receive 59\%. Setting their features to the dataset mean costs 8.8 PDMS points, compared with 2.0 for the current frame (Table~\ref{gps:tab:sens}). (b) For that forecast frame, we measure distance to the waypoint. For the current frame ($t_0$), we measure distance to the selected trajectory. We plot the attention weight of a Gaussian relative to the uniform weight $1/N_Z$. (c) We compare attention inside an annotated vehicle box with attention in a ring from 1 to 4\,m around it. Bars span the interquartile range, and the black lines mark the median. (d) Each map shows the learned spatial bias $b$ of one of the eight heads (Eq.~(7) of the main paper) as a function of the offset of a Gaussian from the waypoint in the ego frame at that waypoint. Green increases the attention logit and blue decreases it. The rectangle marks the ego vehicle.}
\label{gps:fig:attn}
\end{figure*}

\subsection{Attention over the scene memory}\label{gps:attn}
We measure attention for the trajectory selected by LSP. Unless stated otherwise, we average over the three decoder layers, eight attention heads, and eight waypoint queries.

\paragraph{Attention across frames.}
On average, the eight forecast frames receive 59\% of the attention ($\beta_j=0.59$). This share ranges from 0.45 to 0.71 in 90\% of scenes. The current frame receives 0.23, or 2.7 times the share it would receive if all twelve frames had equal weight. The three preceding frames together receive 0.18 (Fig.~\ref{gps:fig:attn}a). Each forecast frame receives 7\% to 9\% of the attention. A waypoint query assigns 7.7\% to the frame at its own time, close to the 7.4\% average across forecast frames.

\paragraph{Attention near the trajectory.}
Fig.~5 of the main paper shows that half of the slots in each frame are Gaussians with a planar footprint. Those slots receive half of the attention. In the forecast frame at the waypoint time, a Gaussian within 2\,m of the waypoint receives 8.5 times the uniform weight. This factor falls to 2.9 at distances of 8 to 16\,m and to 0.6 beyond 16\,m, as shown in Fig.~\ref{gps:fig:attn}b. In the current frame, attention follows the full trajectory. The factor is around 5.2 within 2\,m of the trajectory and around 0.12 beyond 16\,m. The learned spatial bias $b$ varies from $-1.9$ to $2.4$, as shown in Fig.~\ref{gps:fig:attn} (d). Head 2 increases the attention logit inside the ego footprint at the waypoint. Heads 5 and 7 increase it beside the footprint. With bilinear interpolation, the median slope of $b$ is 0.15 per meter and the maximum is 2.9. A one-meter shift can therefore change the bias term of a logit by at most 2.9. This bounds the contribution of $b$ to the logit change $\zeta_e$ in Eq.~\eqref{gps:eq:bound}.

\paragraph{Attention near vehicles.}
For annotated vehicles within 16\,m of a waypoint, we compare attention on Gaussians inside the vehicle box with attention on Gaussians in a ring from 1 to 4\,m around it in Fig.~\ref{gps:fig:attn} (c). The median ratio of attention inside the box to attention in the ring is 0.91 in the current frame. In forecast frames, it is 0.76 when the decoded forecast contains the vehicle and 0.73 when it misses the vehicle. Waypoint queries attend to the region along the trajectory even when the decoded forecast misses a vehicle there.

\paragraph{Attention and forecast quality.}
We test whether LSP gives less attention to forecast frames when GSF misses more vehicles. We use the 255 scenes with at least three annotated vehicle boxes across the four forecast frames at $+1$ to $+4$\,s. As the fraction of missed vehicles increases, the observed frames receive slightly less attention (Spearman rank correlation $-0.17$, $p=0.007$). The forecast attention share $\beta_j$ therefore gives little indication of forecast quality in a scene. The perturbation results below are consistent with LSP averaging information across many Gaussians and responding smoothly to forecast errors.

\begin{figure*}[t]
\centering
\includegraphics[width=\linewidth]{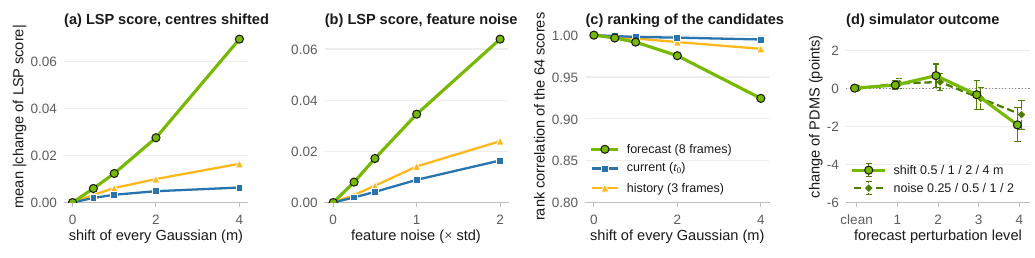}
\caption{\textbf{Effect of scene memory perturbations on LSP.} Each of the 300 random \texttt{navtest} scenes has 64 fixed candidates. (a, b) Mean absolute change in LSP score when we shift the centers of Gaussians or add noise to slot features in one group of frames. (c) Rank correlation between the 64 candidate scores before and after shifting the centers. (d) Mean change in the simulator PDMS of the selected trajectory when we perturb the forecast frames. We compare selections on clean and perturbed memory in each scene. Error bars show the standard error of the paired difference.}
\label{gps:fig:sens}
\end{figure*}

\begin{table}[t]
\centering\small
\setlength{\tabcolsep}{2.8pt}
\caption{\textbf{LSP scores and trajectory selection under scene memory perturbations.} We evaluate 300 randomly sampled \texttt{navtest} scenes using the same 64 candidates per scene, with two random seeds for the perturbations. $|\Delta\hat S|$ is the mean absolute change in LSP score. Rank is the rank correlation between clean and perturbed scores. Noise is in units of the per-channel standard deviation. For rows labeled \emph{features set to mean}, we replace each slot feature in the group with the dataset mean. Sel.\ is the percentage of scenes where LSP selects a different trajectory. $\Delta$PDMS gives the mean paired change in simulator PDMS of the selected trajectory, in points, with its standard error.}
\label{gps:tab:sens}
\begin{tabular}{@{}llcccc@{}}
\toprule
Frames & Perturbation & $|\Delta\hat S|$ & Rank & Sel. & $\Delta$PDMS\\
\midrule
Forecast & shift 1\,m & 0.012 & 0.992 & 16\% & $+0.7\pm0.6$\\
 & shift 2\,m & 0.028 & 0.975 & 34\% & $-0.3\pm0.8$\\
 & shift 4\,m & 0.069 & 0.924 & 54\% & $-1.9\pm0.9$\\
 & noise $\times1$ & 0.035 & 0.947 & 35\% & $-0.5\pm0.6$\\
 & noise $\times2$ & 0.064 & 0.888 & 57\% & $-1.4\pm0.8$\\
 & features set to mean & 0.123 & 0.765 & 78\% & $-8.8\pm1.7$\\
\midrule
Current & shift 2\,m & 0.005 & 0.997 & 7\% & $-0.1\pm0.1$\\
 & features set to mean & 0.025 & 0.956 & 47\% & $-2.0\pm0.8$\\
\midrule
Preceding & shift 2\,m & 0.010 & 0.992 & 11\% & $-0.1\pm0.2$\\
 & features set to mean & 0.035 & 0.946 & 39\% & $-1.2\pm0.7$\\
\bottomrule
\end{tabular}
\end{table}

\subsection{Sensitivity to scene memory perturbations}\label{gps:sens}
\paragraph{Setup.}
We independently perturb each temporal group: the eight forecast frames, the current frame, and the three preceding frames. The scene memory is then rebuilt, and the same 64 candidates are rescored using the trained LSP without retraining. \emph{Shift} moves the center of each Gaussian by 0.5, 1, 2, or 4\,m in an independent random direction. \emph{Noise} adds Gaussian noise to each slot feature. Its standard deviation is 0.25, 0.5, 1, or 2 times the standard deviation of each feature channel. \emph{Features set to mean} replaces every slot feature in the group with the dataset mean and keeps the Gaussian centers and shapes. We use two seeds for the shifts and feature noise. Fixing the candidates isolates the effect on LSP. In each scene, we compare the trajectories LSP selects with clean and perturbed memory, then compare their simulator scores.

\paragraph{Effect on LSP scores.}
The mean absolute change in LSP score grows approximately linearly with the displacement of the forecast Gaussians (Fig.~\ref{gps:fig:sens}a). The slope is 0.016 per meter. The smooth response over the tested range agrees with the analysis in Sec.~\ref{gps:analysis}. Across the three types of perturbation, the forecast frames account for 61\% to 69\% of the total score change across groups and receive 59\% of the attention. The preceding frames account for 19\% to 23\% of the change and receive 18\% of the attention. The current frame accounts for 10\% to 16\% of the change and receives 23\% of the attention.

\paragraph{Effect on trajectory selection.}
A 2\,m shift of the forecast Gaussians changes the selected trajectory in 34\% of scenes (Table~\ref{gps:tab:sens}, Fig.~\ref{gps:fig:sens}d). The rank correlation between the clean and perturbed scores is 0.975. The mean paired change in simulator PDMS is $-0.3\pm0.8$ points. For shifts up to 2\,m or feature noise up to one standard deviation in the forecast frames, the mean change ranges from $-0.5$ to $+0.7$ points. Mean PDMS falls by $1.9\pm0.9$ points at 4\,m and by $1.4\pm0.8$ points at two standard deviations of noise.

\paragraph{Contribution of forecast features.}
Setting forecast slot features to the dataset mean lowers PDMS by $8.8\pm1.7$ points. LSP then selects a different trajectory in 78\% of scenes. The same change lowers PDMS by $2.0\pm0.8$ points for the current frame and $1.2\pm0.7$ points for the preceding frames. These results measure how much the trained LSP relies on the features in each group at inference. Table~3 of the main paper evaluates a planner trained without Gaussian futures. Its PDMS falls by 1.6 points on the full \texttt{navtest} set.

\paragraph{Effect on PTG.}
The random shifts and noise above affect each Gaussian independently. We also measure how they affect PTG, which reads the same scene memory. A 2\,m shift of the forecast Gaussians moves the nominal PTG trajectory by 0.02\,m on average. Feature noise at one standard deviation moves it by 0.57\,m. Sec.~\ref{gps:controlled} evaluates structured errors that add vehicles to the forecast or remove them.

\begin{figure}[t]
\centering
\includegraphics[width=.88\linewidth]{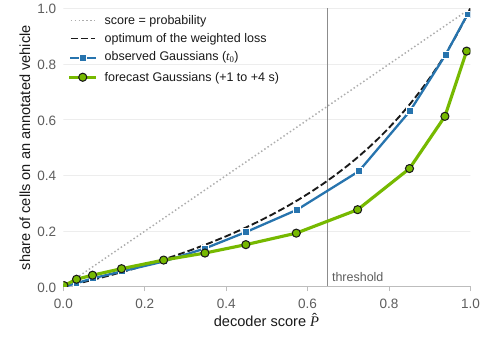}
\caption{\textbf{Vehicle decoder scores on 300 random \texttt{navtest} scenes.} For each score, we plot the fraction of cells that fall inside an annotated vehicle box. On observed Gaussians, this fraction follows the dashed curve given by Eq.~\eqref{gps:eq:calib}. On forecast Gaussians, fewer cells at the same score fall inside a vehicle box.}
\label{gps:fig:calib}
\end{figure}

\subsection{Vehicle evidence below the decoding threshold}\label{gps:prob}
In Fig.~5 of the main paper, we highlight a forecast Gaussian when the BEV decoder classifies its location as a vehicle. PTG and LSP use the Gaussian tokens directly. Here we use the decoder to examine the tokens at vehicle locations where the score falls below the decoding threshold.

\paragraph{Vehicle decoder scores.}
At frame $i$, the decoder projects a learned embedding of each Gaussian onto the BEV grid using its footprint $\mathcal N_{i,n}$. This gives the feature map $F_i$. A convolutional network uses $F_i$ and the sum of the footprints to predict a score $\hat P$ for each cell,
\begin{equation}
\begin{aligned}
\mathcal N_{i,n}(\mathbf x)&=\exp\!\big(-\tfrac12(\mathbf x-\mu_{i,n})^{\!\top}\Sigma_{i,n}^{-1}(\mathbf x-\mu_{i,n})\big),\\
F_i(\mathbf x)&=\frac{\sum_{n}\mathcal N_{i,n}(\mathbf x)\,\operatorname{MLP}(f_{i,n},g_{i,n})}{\sum_{n}\mathcal N_{i,n}(\mathbf x)},\\
\hat P(\mathbf x)&=\operatorname{sigm}\!\big(\operatorname{CNN}\big[F_i,\textstyle\sum_n\mathcal N_{i,n}\big](\mathbf x)\big),
\end{aligned}
\label{gps:eq:splat}
\end{equation}
where the scales and heading in $g_{i,n}$ define $\Sigma_{i,n}$. We train the decoder on observed \texttt{navtrain} Gaussians with binary cross-entropy. We weight the positive term by $\lambda_+=3$. For a cell with vehicle probability $P_{\rm veh}$, the score that minimizes the expected loss is $\lambda_+P_{\rm veh}/(\lambda_+P_{\rm veh}+1-P_{\rm veh})$. Inverting this relation gives the vehicle probability implied by the decoder score,
\begin{equation}
P_{\rm veh}(\mathbf x)=\frac{\hat P(\mathbf x)}{\hat P(\mathbf x)+\lambda_+\big(1-\hat P(\mathbf x)\big)} .
\label{gps:eq:calib}
\end{equation}
We chose the decoder threshold of 0.65 on held-out \texttt{navtrain} drives. It corresponds to $P_{\rm veh}=0.38$. On observed \texttt{navtest} frames, the fraction of cells inside annotated vehicle boxes is within 0.06 of Eq.~\eqref{gps:eq:calib} (Fig.~\ref{gps:fig:calib}). On forecast frames, this fraction still increases with the score, but the decoder is overconfident. At $\hat P=0.85$, 43\% of cells fall inside a vehicle box, compared with the 65\% given by Eq.~\eqref{gps:eq:calib}. A forecast can give a high score to a cell even when it places the vehicle at the wrong location.

\paragraph{Vehicle boxes with no cell above threshold.}
We use the decoded maps shown in the scene figures and count all 6{,}520 annotated vehicle boxes at least 3\,m long in the decoded area. At $+1$, $+2$, $+3$ and $+4$\,s, the fraction of boxes with no cell above threshold is 22\%, 34\%, 43\% and 47\%, respectively. Of these 2{,}350 missed boxes, 56\% still contain a cell with $\hat P\ge0.1$. The fraction is 12\% when we place the same boxes at random unoccupied locations in each scene. For parked or slow vehicles, 75\% of the missed boxes reach $\hat P\ge0.1$, and the median of the highest score in each box is 0.32. For vehicles moving faster than 1\,m/s, the corresponding values are 47\% and 0.08. Among those with no decoded vehicle within 3\,m, only 29\% reach $\hat P\ge0.1$, compared with 11\% at random locations. The median peak score in these boxes is 0.02. The threshold therefore hides some evidence of stationary vehicles. The low scores for missed moving vehicles suggest that the forecast itself contains little evidence at their true locations. In the analysis in Sec.~\ref{gps:forecast}, about three quarters of the missed boxes lie behind the ego vehicle at the time of the forecast frame.

\begin{figure*}[tp]
\centering
\includegraphics[width=.98\linewidth]{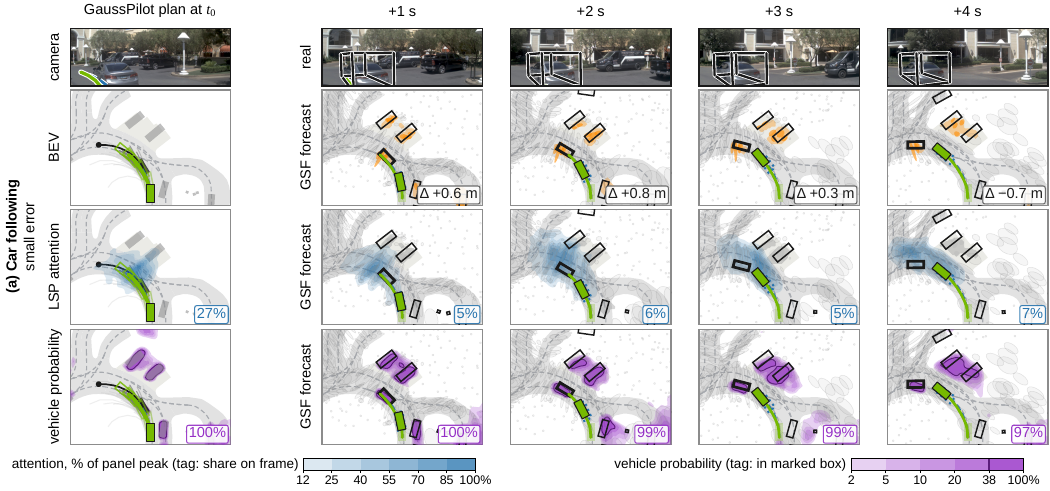}\\[2pt]
\includegraphics[width=.98\linewidth]{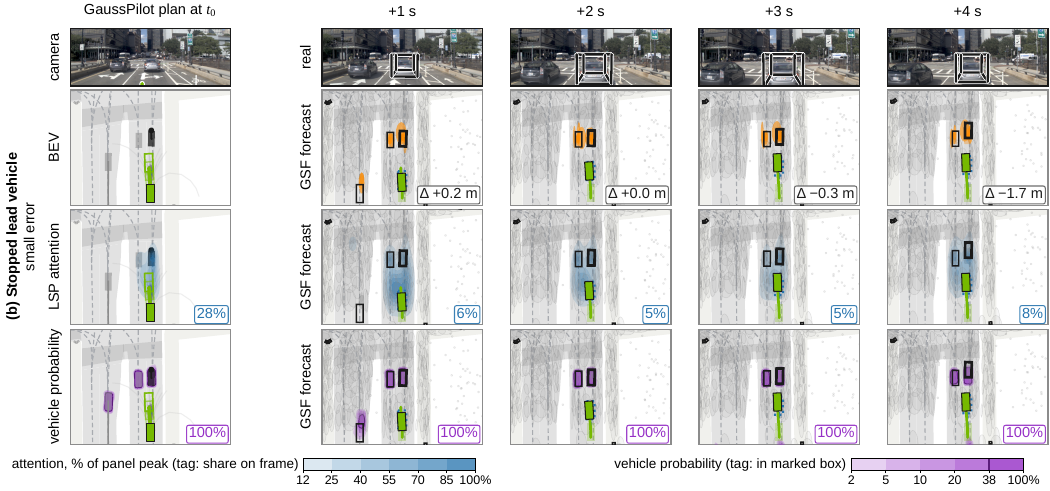}
\caption{\textbf{GSF forecasts, LSP attention and vehicle decoder scores in two scenes with accurate forecasts.} The first two rows follow Fig.~5 of the main paper. At $t_0$, we show the selected trajectory in green, the other candidates and the recorded human trajectory in dotted blue. The next four columns show the logged front camera views and GSF forecasts from $+1$ to $+4$\,s. Orange Gaussians decode as vehicles. Black boxes mark annotated agents, and the thick box marks the vehicle we follow. $\Delta$ is the offset, along the marked vehicle's direction of motion, from its annotated box to the nearest vehicle in the decoded forecast. The label reads "missed" when no decoded vehicle lies near the marked vehicle. When the forecast has lost the marked vehicle but another road user's forecast lies nearby, $\Delta$ refers to that vehicle. The third row shows each waypoint query's attention to Gaussians at that time in blue, scaled by its peak value. The first column shows attention from all waypoint queries to the $t_0$ frame. Each label gives the fraction of attention on that frame. The fourth row shows $P_{\rm veh}$ from Eq.~\eqref{gps:eq:calib} in purple, starting with the observed frame. Each label gives the highest value inside the marked box. (a) The ego vehicle follows the marked vehicle through a curve. (b) The selected trajectory stops behind the stationary lead vehicle. In both scenes, the longitudinal prediction error stays within 1.7\,m, and the peak $P_{\rm veh}$ in the box is at least 97\% at every horizon. Both selected trajectories receive a PDMS of 1.}
\label{gps:fig:scenes_ref}
\end{figure*}

\begin{figure*}[tp]
\centering
\includegraphics[width=.98\linewidth]{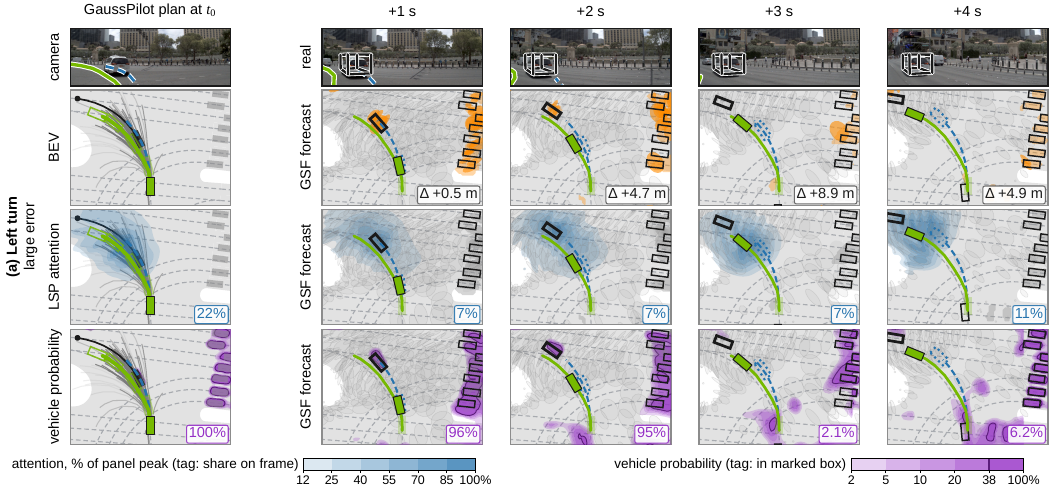}\\[2pt]
\includegraphics[width=.98\linewidth]{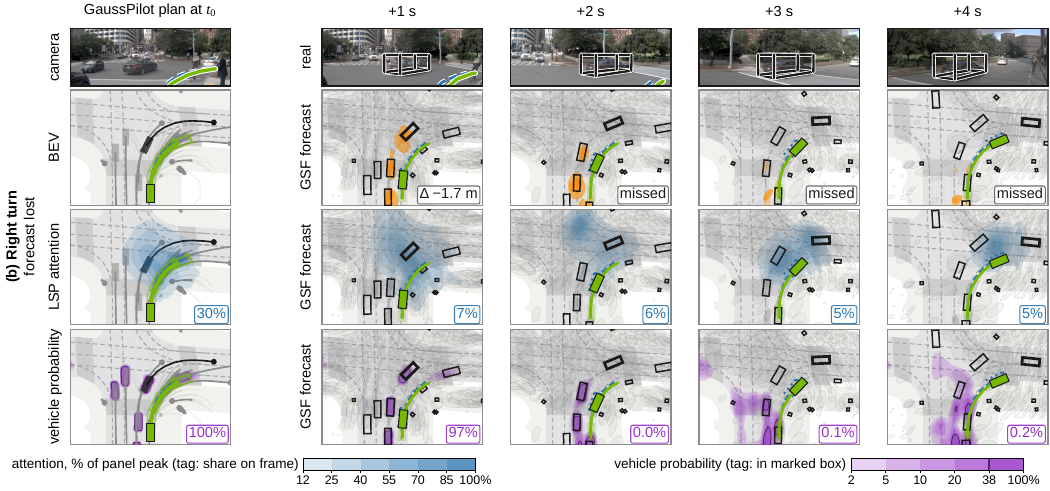}
\caption{\textbf{GSF displaces or misses a moving vehicle.} The layout follows Fig.~\ref{gps:fig:scenes_ref}. (a) In scene (c) of Fig.~5 of the main paper, GSF follows the marked vehicle for two seconds and then loses it. The peak $P_{\text{veh}}$ in its box falls from 95\% at +2\,s to 2\% at +3\,s, and from then on $\Delta$ refers to another closest vehicle. (b) From $+2$\,s onward, GSF misses the marked vehicle (labeled \emph{missed}). The peak $P_{\rm veh}$ in its box stays below 1\%. In both scenes, attention stays near the selected trajectory, which receives a PDMS of 1.}
\label{gps:fig:scenes}
\end{figure*}

\begin{figure*}[tp]
\centering
\includegraphics[width=.98\linewidth]{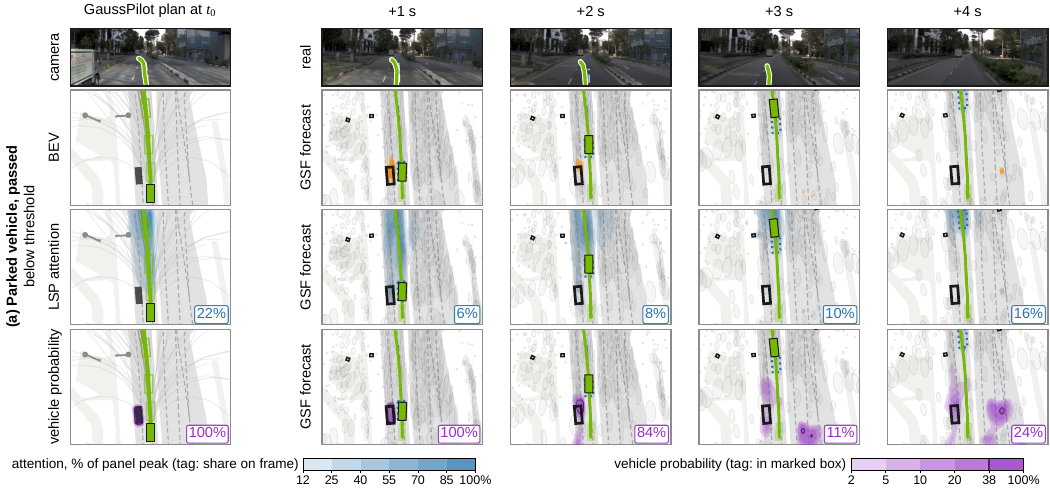}\\[2pt]
\includegraphics[width=.98\linewidth]{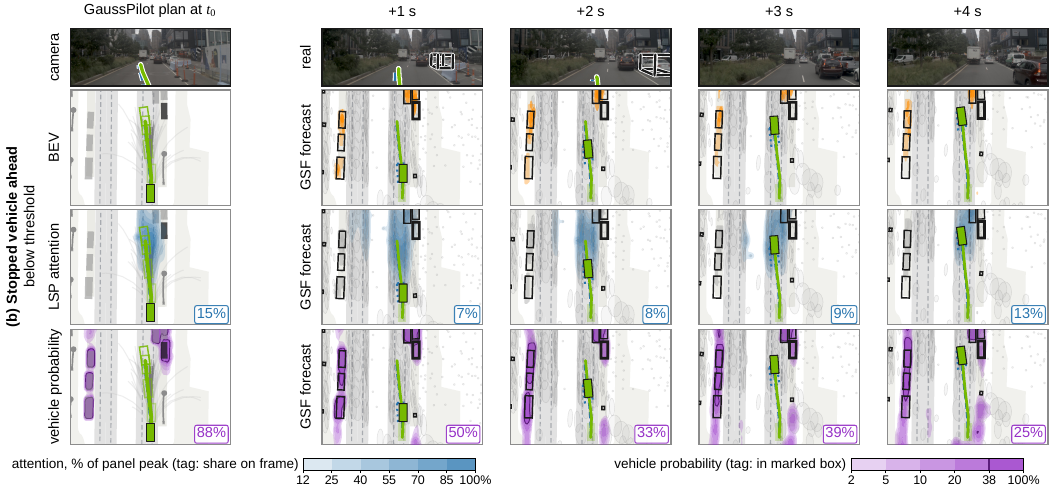}
\caption{\textbf{A stationary vehicle falls below the decoding threshold.} The layout follows Fig.~\ref{gps:fig:scenes_ref}, with the displacement label omitted. The threshold corresponds to $P_{\rm veh}=38\%$. (a) The ego vehicle passes the marked parked vehicle between $+1$ and $+2$\,s. The decoder still detects it at $+2$\,s. The peak $P_{\rm veh}$ in its box then falls below threshold, reaching 11\% at $+3$\,s and 24\% at $+4$\,s. (b) The marked vehicle is stationary beside the ego lane. The ego vehicle approaches it and has yet to pass it at $+4$\,s. From $+1$ to $+4$\,s, the peak $P_{\rm veh}$ in its box is 50\%, 33\%, 39\% and 25\%, respectively. The vehicle is above threshold in two of the four frames. Both selected trajectories receive a PDMS of 1.}
\label{gps:fig:scenes_parked}
\end{figure*}

\begin{figure*}[p]
\centering
\includegraphics[width=.98\linewidth]{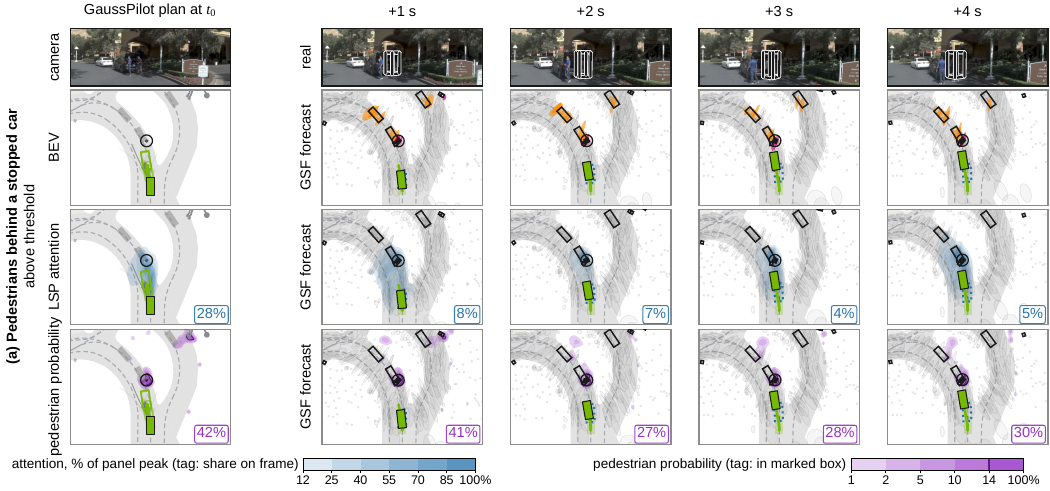}\\[2pt]
\includegraphics[width=.98\linewidth]{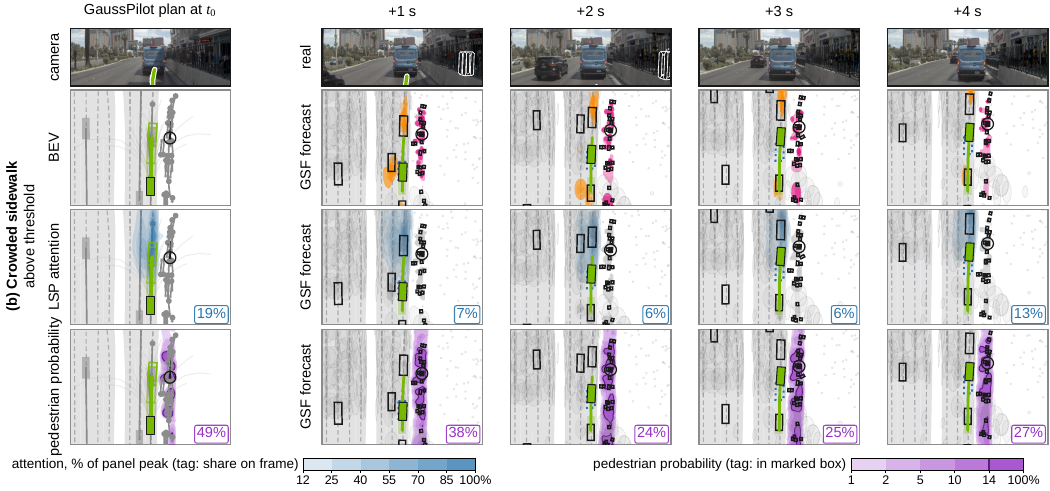}
\caption{\textbf{Scenes with pedestrians.} The layout follows Fig.~\ref{gps:fig:scenes_parked}. Pink Gaussians decode as vulnerable road users, and orange Gaussians decode as vehicles. The box in the camera views and the thin circle in BEV mark the same pedestrian. The fourth row shows $P_{\rm ped}$. In both scenes, its peak at the marked pedestrian stays above the 14\% decoding threshold at every time shown. (a) The selected trajectory stops before two pedestrians standing behind a stopped car. (b) The selected trajectory stays in its lane as pedestrians walk along the adjacent sidewalk. Both selected trajectories receive a PDMS of 1.}\label{gps:ped}
\end{figure*}

\subsection{Example scenes}\label{gps:scenes}
Figs.~\ref{gps:fig:scenes_ref} to~\ref{gps:fig:scenes_parked} show the GSF forecast, LSP attention and vehicle decoder scores for six scenes. Each pair illustrates one of the three cases below. Fig.~\ref{gps:fig:scenes}a shows scene (c) of Fig.~5 in the main paper. We chose Fig.~\ref{gps:fig:scenes}b by hand. The other four scenes come from the random sample of 300.

\paragraph{Accurate forecast (Fig.~\ref{gps:fig:scenes_ref}).}
The decoded forecast follows the marked vehicle. The peak $P_{\rm veh}$ in its box stays at or above 97\%. Each waypoint query attends to a region within several meters of its waypoint.

\paragraph{Moving vehicles with a position error or missed detection (Fig.~\ref{gps:fig:scenes}).}
In (a), the decoder gives a high score at the wrong location. In (b), the marked vehicle disappears from the decoded forecast at $+2$\,s, as in the missed moving vehicles in Sec.~\ref{gps:prob}. In both examples, LSP attention stays near the selected trajectory.

\paragraph{A stationary vehicle falls below the threshold (Fig.~\ref{gps:fig:scenes_parked}).}
In frames where the marked vehicle falls below threshold, the peak $P_{\rm veh}$ in its box ranges from 11\% to 33\%. In (a), the forecast loses the vehicle after the ego vehicle passes it. This is the more common case (Sec.~\ref{gps:forecast}). In (b), the vehicle falls below threshold before the ego vehicle passes it.

\paragraph{Pedestrians (Fig.~\ref{gps:ped}).}
In (a), LSP predicts a mean no-collision score of 0.14 for the eight candidates that pass within 0.5\,m of a pedestrian, which is lower than 0.96 for the other 56. This implies that LSP can respond effectively to pedestrians near the path. In (b), the decoded forecast keeps the pedestrians along the sidewalk, and the candidates that reach them also leave the drivable area.

\section{Accuracy of the GSF forecast}\label{gps:forecast}
We evaluate GSF on the 300 random scenes in Sec.~\ref{gps:evidence}. GSF predicts features in the space of a frozen encoder, following DINO-Foresight ~\cite{karypidis2026dino}. The encoder extracts \emph{teacher tokens} from logged future frames. These tokens provide the training targets for GSF (Eq.~(3) of the main paper). We also compare GSF with a \emph{copy} of the current Gaussians. This is the forecast at initialization because the prediction heads start at zero (Eq.~(2)). We express all three sets of tokens in the current ego frame. The teacher tokens serve as the reference for feature accuracy. For decoded vehicle coverage, the copy can score higher, as it does for stationary vehicles behind the ego vehicle in Table~\ref{gps:tab:forecast}.

\begin{figure*}[t]
\centering
\includegraphics[width=\linewidth]{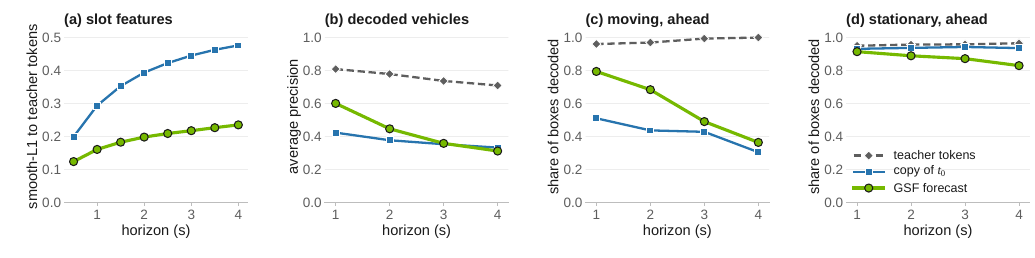}
\caption{\textbf{GSF forecast accuracy on 300 random \texttt{navtest} scenes.} We compare GSF with a copy of the current frame and with teacher tokens from the logged future frame. (a) Smooth-$\ell_1$ distance to the teacher features for Gaussians. (b) Average precision of vehicle scores on the BEV grid. (c, d) Percentage of boxes ahead of the ego vehicle that contain a decoded vehicle cell, for moving and stationary vehicles, respectively.}
\label{gps:fig:forecast}
\end{figure*}

\begin{table}[t]
\centering\small
\setlength{\tabcolsep}{2.7pt}
\caption{\textbf{Percentage of annotated vehicle boxes that contain a decoded vehicle cell.} We report coverage at $+2$ and $+4$\,s on 300 random \texttt{navtest} scenes. We include vehicles also annotated at $t_0$. We classify a vehicle as moving if its speed since $t_0$ exceeds 1\,m/s. Ahead and behind refer to the ego position at each forecast time.}
\label{gps:tab:forecast}
\begin{tabular}{@{}lcccccccc@{}}
\toprule
 & \multicolumn{4}{c}{Moving} & \multicolumn{4}{c}{Stationary}\\
\cmidrule(lr){2-5}\cmidrule(l){6-9}
 & \multicolumn{2}{c}{ahead} & \multicolumn{2}{c}{behind} & \multicolumn{2}{c}{ahead} & \multicolumn{2}{c}{behind}\\
Horizon (s) & 2 & 4 & 2 & 4 & 2 & 4 & 2 & 4\\
\midrule
Teacher tokens & 97 & 100 & 75 & 74 & 96 & 97 & 75 & 66\\
Copy of $t_0$ & 44 & 31 & 31 & 31 & 94 & 94 & 88 & 91\\
GSF forecast & 68 & 36 & 41 & 37 & 89 & 83 & 65 & 50\\
\midrule
Boxes & 231 & 118 & 328 & 297 & 543 & 376 & 487 & 524\\
\bottomrule
\end{tabular}
\end{table}

\paragraph{Feature and position errors.}
For Gaussians with geometry, the smooth-$\ell_1$ distance between predicted and teacher features increases from 0.12 at $+0.5$\,s to 0.24 at $+4$\,s, compared to an increase from 0.20 to 0.48 for the copy (Fig.~\ref{gps:fig:forecast}a). Over the same interval, cosine similarity to the teacher features decreases from 0.86 to 0.69 for GSF and from 0.78 to 0.40 for the copy. The mean distance to the teacher slot centers grows from 1.0 to 2.4\,m for GSF and from 3.2 to 23.0\,m for the copy. Ego motion accounts for most of the error in the copy because each frame's slots are anchored to the ego pose at that time. GSF predicts this motion without access to future ego poses.

\paragraph{Vehicle decoding.}
We apply the vehicle decoder from Sec.~\ref{gps:prob} to all three token sets. We compare its scores with annotated vehicle boxes on grid cells within range of both the current and future frames. The decoder was trained only on observed frames, so it has not seen GSF predictions during training. With teacher tokens, its average precision is 0.81 at $+1$\,s and 0.71 at $+4$\,s (Fig.~\ref{gps:fig:forecast}b). At $+1$, $+2$, $+3$ and $+4$\,s, GSF reaches 0.60, 0.45, 0.36 and 0.31. The copy reaches 0.42, 0.38, 0.35 and 0.33. GSF scores higher in the first two seconds. The two methods have similar scores at longer horizons, and both score below the teacher tokens.

\paragraph{Moving and stationary vehicles. }Table~\ref{gps:tab:forecast} includes vehicle boxes at least 3\,m long and within range of both frames. To measure vehicle motion, we require an annotation at $t_0$, yielding 1{,}668, 1{,}589, 1{,}455, and 1{,}315 boxes at $+1$, $+2$, $+3$, and $+4$\,s, respectively. At each forecast time, the boxes are grouped by motion and position relative to the ego vehicle.

For moving vehicles ahead, GSF covers 80\%, 68\%, 49\% and 36\% of boxes across the four horizons. The copy covers 51\%, 44\%, 43\% and 31\%. Teacher tokens cover at least 96\% at each horizon (Fig.~\ref{gps:fig:forecast}c). For stationary vehicles ahead, GSF coverage falls from 92\% at $+1$\,s to 83\% at $+4$\,s. The copy covers 93\% to 94\% (Fig.~\ref{gps:fig:forecast}d). Behind the ego vehicle, coverage falls from 79\% to 69\% for teacher tokens and from 68\% to 45\% for GSF. This region contains 53\% of all boxes but 73\% of the boxes GSF misses. Across moving and stationary vehicles ahead, GSF covers 87\%, 83\%, 77\% and 72\% of boxes. Across all four groups, it covers 79\%, 69\%, 60\% and 55\%.

Vehicles first annotated after $t_0$ account for another 36 to 175 boxes per horizon. GSF covers 10\% to 17\% of these boxes, and teacher tokens cover 56\% to 77\%. Sec.~\ref{gps:prob} includes these vehicles and boxes outside the range of one of the two frames. It uses the same decoding as the scene figures, which use the current-frame decoding beyond the sensor range of the future frame. With this protocol, coverage at $+4$\,s is 53\%.

\paragraph{Implications for planning.}
GSF is least accurate for moving vehicles at longer horizons. We train LSP on GSF predictions so that it sees these errors during training (Sec.~3.4 of the main paper). GSF captures moving vehicles that the copy misplaces. Observed frames retain evidence of stationary vehicles that GSF can miss. LSP reads both from the shared scene memory. Replacing the features of either group with their mean lowers PDMS (Table~\ref{gps:tab:sens}). The standard decoding threshold also hides some evidence of vehicles. Lowering the threshold from 0.65 to 0.1 raises coverage in Table~\ref{gps:tab:forecast} from 79\%, 69\%, 60\% and 55\% to 92\%, 88\%, 84\% and 82\% at $+1$ to $+4$\,s, consistent with Sec.~\ref{gps:prob}.

\section{Controlled forecast errors}\label{gps:controlled}
\begin{figure*}[t]
\centering
\includegraphics[width=.96\linewidth]{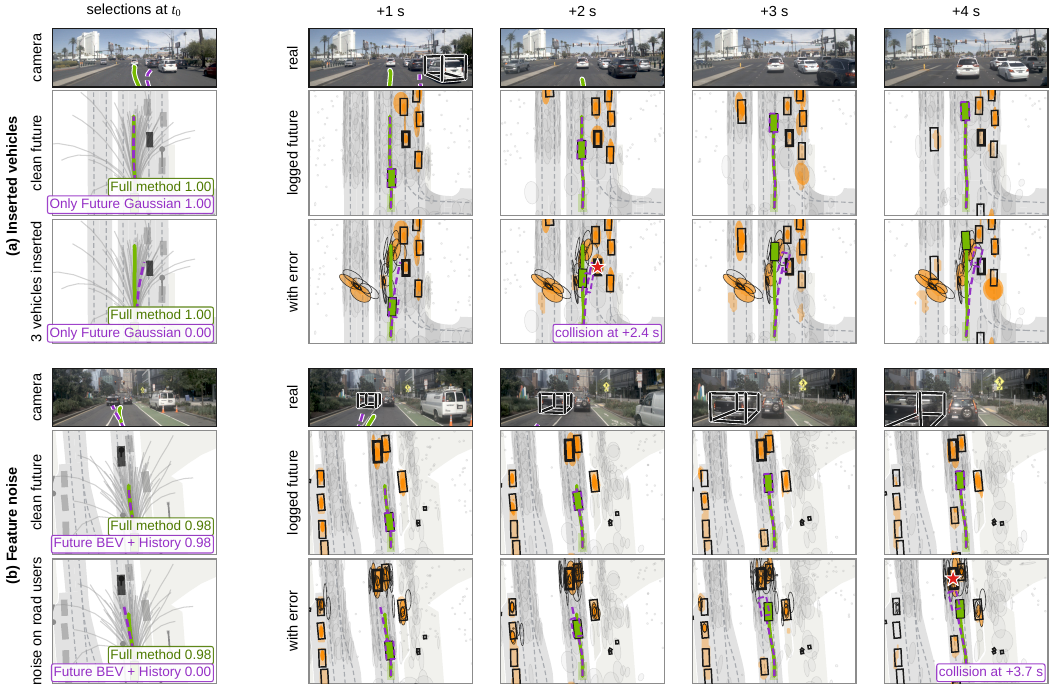}
\caption{\textbf{Candidate selection under controlled forecast errors.} Each example follows the layout of Fig.~5 of the main paper. The three rows show front-camera images, future tokens from logged frames, and the same tokens after perturbation. Green shows the trajectory that GaussPilot selects. The dashed purple line shows the trajectory selected by a comparison scorer from Fig.~3 of the main paper. Labels in the first panel give both simulator scores (PDMS). Gray lines show the other candidates. The green box shows the ego vehicle on the trajectory that GaussPilot selects, and the dashed purple box shows it on the trajectory from the comparison scorer. Black boxes mark annotated agents, and the thick box marks the vehicle hit. Orange marks Gaussians on decoded vehicles, and gray marks the other Gaussians. Thin outlines mark the perturbed Gaussians. The red star marks the simulated collision. (a) With three phantom vehicles, the future-only Gaussian scorer selects a detour that hits a stationary vehicle at $+2.4$\,s. (b) We add feature noise of one standard deviation to road users. Both scorers use history. The BEV-future scorer selects a different trajectory that hits the vehicle ahead at $+3.7$\,s. GaussPilot keeps its original selection in both examples.}\label{gps:paired}
\end{figure*}

In Fig.~3 of the main paper, all scorers rank the same 64 PTG candidates. The PDM simulator scores each candidate in the original logged scene. A change to the scorer input, such as adding a phantom vehicle, can change which candidate the scorer selects. Each candidate keeps its original simulator score. Fig.~\ref{gps:paired} shows two examples.

\paragraph{Scorer inputs.}
The four scorers use either Gaussian future tokens or BEV features decoded from them. Each representation is tested with and without historical Gaussian tokens. To build the clean reference for this experiment, the frozen encoder extracts Gaussian slots from logged future frames. The BEV decoder reads the Gaussian memories and is trained on observed \texttt{navtrain} frames. The Gaussian scorer queries the tokens directly. A \emph{future-only} scorer uses only future tokens or the corresponding decoded BEV features to rank the shared candidates.

\paragraph{Perturbations.}
We perturb road users whose decoded BEV components overlap the area swept by the candidate trajectories. For localization errors, we shift their centers by 0.5, 1, or 2\,m. For representation errors, we add feature noise with a standard deviation of 0.25, 0.5, or 1 times the channel standard deviation. To simulate missed detections, we replace the features and shape of 25\%, 50\%, or 75\% of the objects with those of a nearby background slot. For false positives, we add one, two, or three stationary phantom vehicles. We average \texttt{navtest} PDMS over three seeds with nested perturbations.

\paragraph{Effect of history and future representation.}
With three phantom vehicles, adding observed history to the Gaussian scorer raises PDMS from 89.60 to 94.82. Under feature noise of one standard deviation, both scorers use history. GaussPilot reaches 95.73 PDMS and the BEV-future scorer reaches 92.98. PDMS can be higher in Fig.~3 than in Table~1 because the Gaussian tokens in Fig.~3 come from logged future frames. In Table~1, GSF predicts those slots from past and current observations.

\paragraph{Groups by forecast accuracy (Fig.~4 of the main paper).}
As in Table~1, GSF predicts all future tokens in Fig.~4 from four observed frames. Each panel groups scenes by a different measure of forecast accuracy. The left panel ranks all 12,146 \texttt{navtest} scenes by the feature and geometry losses in Eq.~(3), averaged over eight forecast frames. Lower loss indicates a better forecast. The right panel measures dynamic IoU between decoded forecasts and annotated boxes for vehicles and vulnerable road users on a 0.5\,m grid. We use the area swept by the candidate ego footprints, expanded by a 2\,m margin, within the forward sensor range. This is the critic region in Fig.~4. The region is formed separately for each forecast frame from the candidate footprints at that frame, and is restricted to the area ahead of the ego vehicle of that frame. IoU is averaged over frames with a nonempty union. We rank the 8,389 scenes with at least 36 annotated dynamic cells across the horizon. Higher IoU indicates a better forecast. The four quartiles contain different scenes. Within each scene, every scorer ranks the same 64 candidates.

GaussPilot has the highest PDMS in each group. In the right panel, one comparison scorer shows a smaller drop from the highest-IoU group (best) to the lowest IoU group (poor). In the lowest IoU group, GaussPilot scores 90.85 PDMS and the next best scorer reaches 90.06.

\section{Additional qualitative results}\label{gps:qualitative}
\begin{figure*}[p]
\centering
\includegraphics[width=\linewidth]{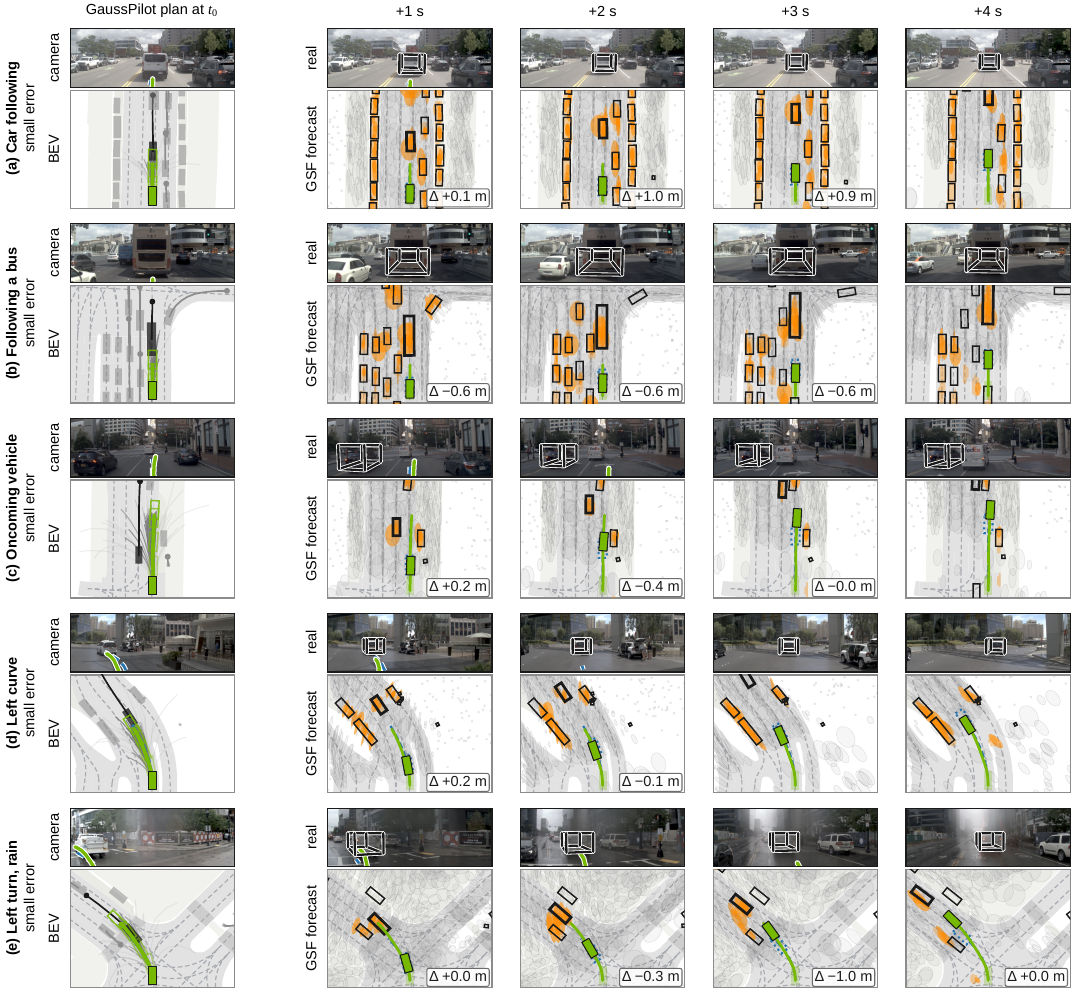}
\caption{\textbf{Scenes with a small forecast error.} As in Fig.~5 of the main paper, the left column shows the selected trajectory (green), the other candidates, and the logged human trajectory (dotted blue) at $t_0$. The other columns show the front-camera images and GSF forecasts from $+1$ to $+4$\,s. Orange marks forecast Gaussians on decoded vehicles. Black boxes show annotated road users. The thick box marks the vehicle we analyze. A negative value means the forecast falls behind the vehicle.}\label{gps:qual_small}
\end{figure*}

\begin{figure*}[p]
\centering
\includegraphics[width=\linewidth]{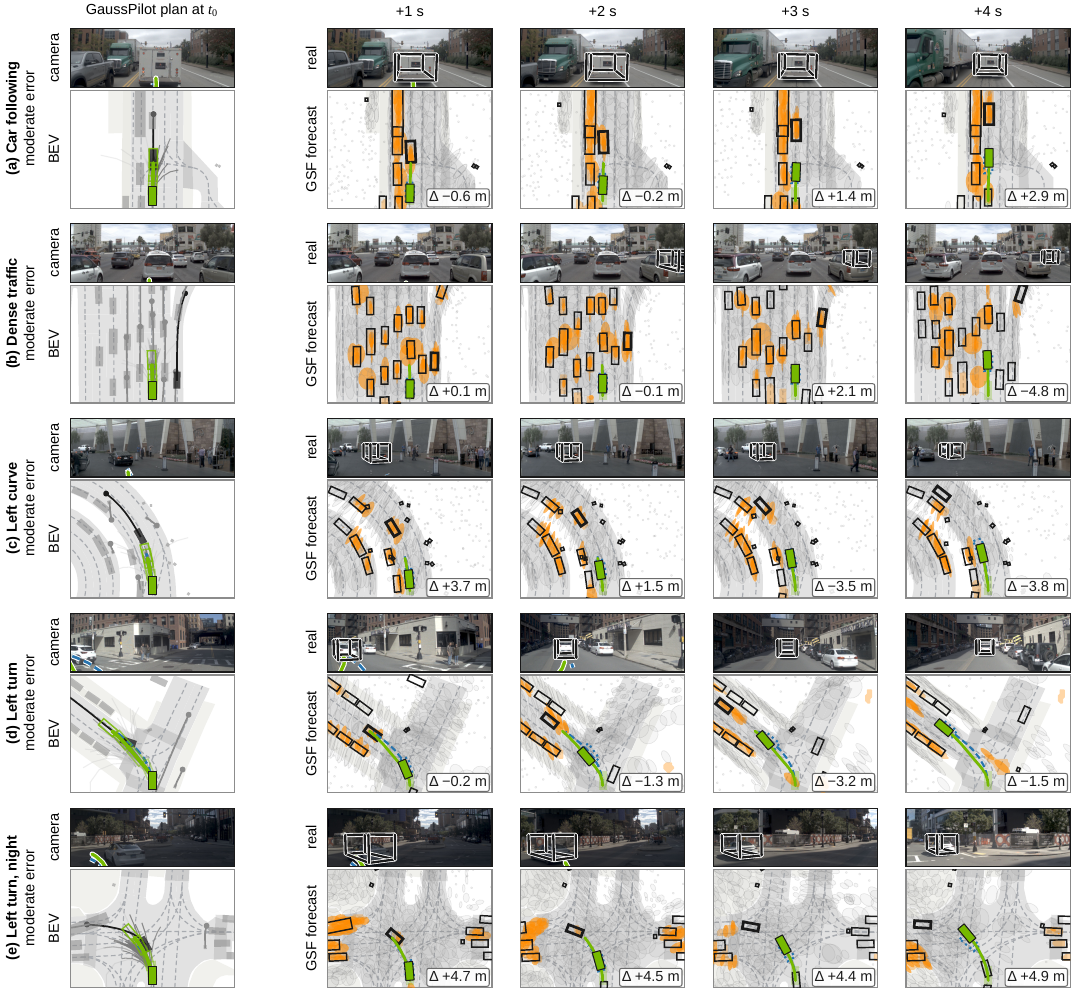}
\caption{\textbf{Scenes with a moderate forecast error.} The layout follows Fig.~\ref{gps:qual_small}. The marked vehicle remains visible in the decoded forecast, but its position is off by several meters at later times.}\label{gps:qual_moderate}
\end{figure*}

\begin{figure*}[p]
\centering
\includegraphics[width=\linewidth]{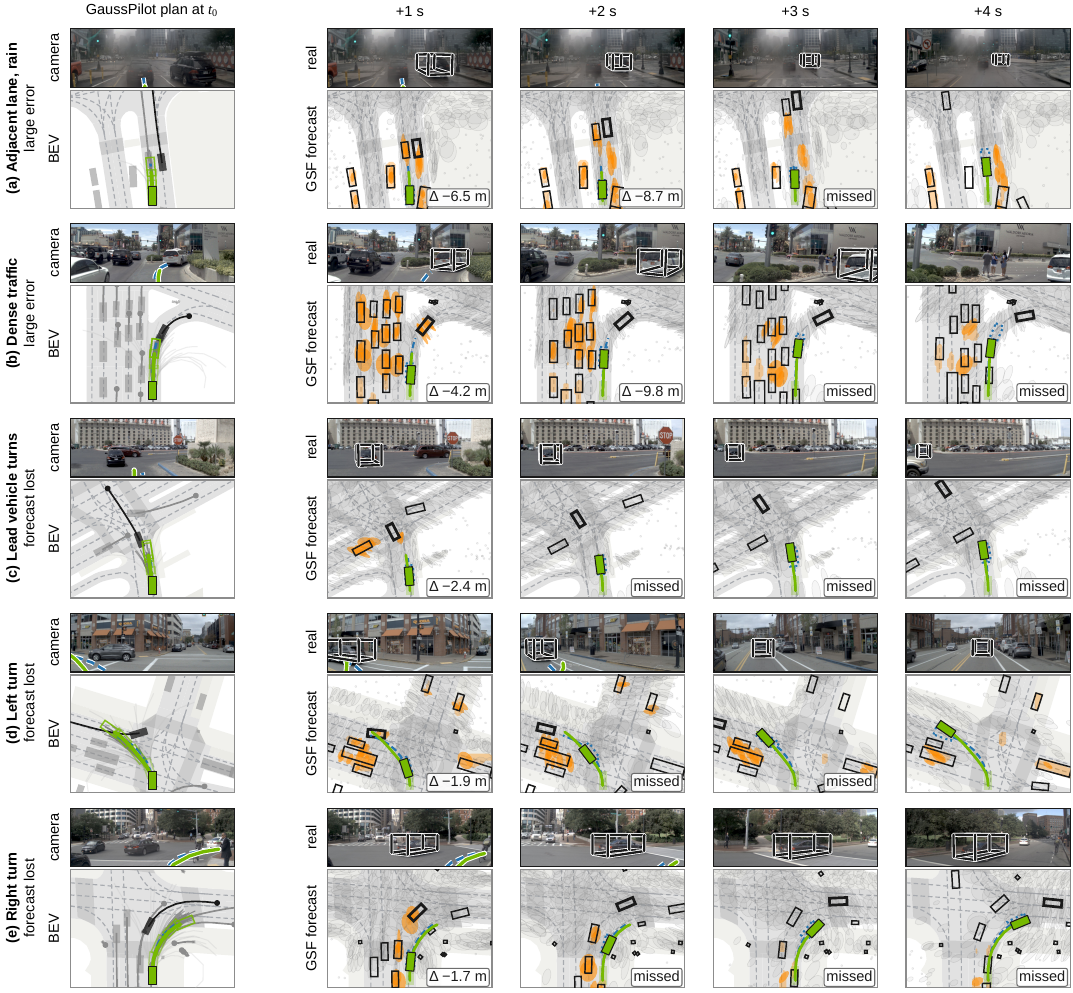}
\caption{\textbf{Scenes with a large forecast error.} The layout follows Fig.~\ref{gps:qual_small}. In (a) and (b), $\Delta$ exceeds 4 m before the marked vehicle disappears from the decoded forecast at $+3$\,s. In (c) through (e), it disappears at $+2$\,s. The label then reads \emph{missed}.}\label{gps:qual_large}
\end{figure*}

Figures~\ref{gps:qual_small} to \ref{gps:qual_large} show fifteen additional \texttt{navtest} scenes in the same layout as Fig.~5 of the main paper. We selected these scenes by hand to show different maps, maneuvers, traffic conditions, and weather. We group them by the forecast error for the marked vehicle. The selected trajectory has a PDMS of 1 in thirteen scenes. It scores 0.97 in Fig.~\ref{gps:qual_moderate}e and 0.99 in Fig.~\ref{gps:qual_large}b.

\subsection{Examples from the random sample}\label{gps:morescenes}
\begin{figure*}[p]
\centering
\includegraphics[width=.98\linewidth]{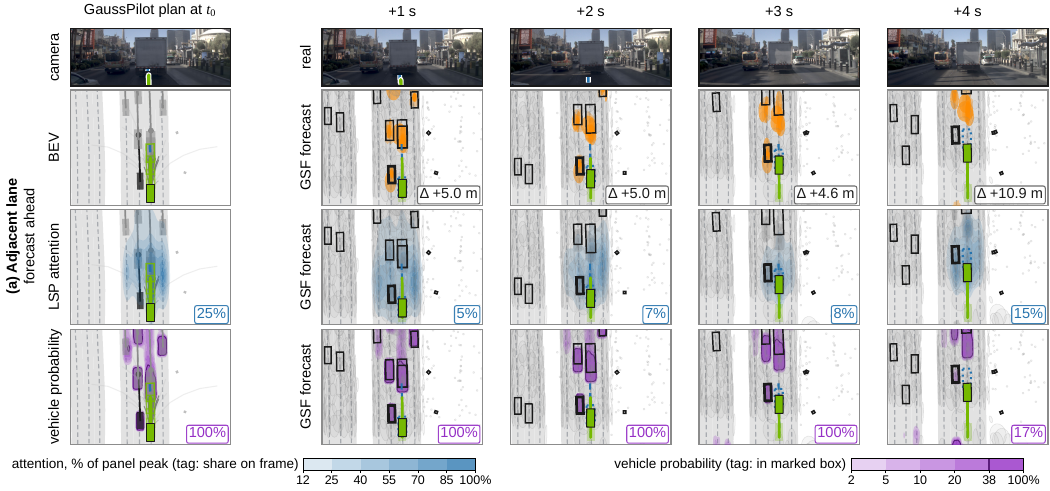}\\[2pt]
\includegraphics[width=.98\linewidth]{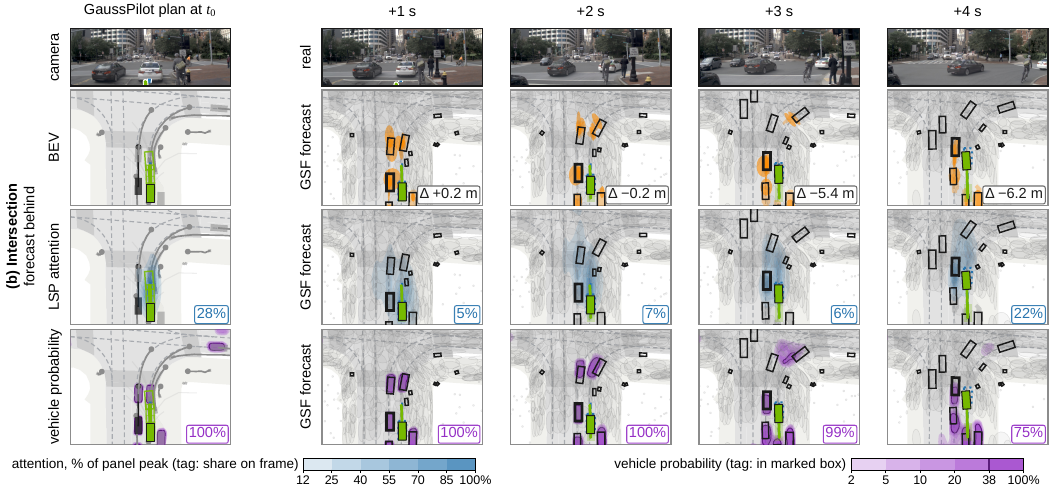}
\caption{\textbf{Position errors for moving vehicles.} The layout follows Fig.~\ref{gps:fig:scenes_ref}. In (a), the marked vehicle in the adjacent lane accelerates from 1.8 to 5.2\,m/s. The forecast places it 5\,m too far ahead. At $+4$\,s, the error reaches 10.9\,m and $P_{\rm veh}$ in its annotated box is 17\%. In (b), the marked vehicle starts moving at an intersection. The forecast falls 5.4\,m behind at $+3$\,s and 6.2\,m behind at $+4$\,s. At $+4$\,s, $P_{\rm veh}$ in its box is 75\%. The selected trajectory has a PDMS of 1 in both scenes.}\label{gps:more_moving}
\end{figure*}

\begin{figure*}[p]
\centering
\includegraphics[width=.98\linewidth]{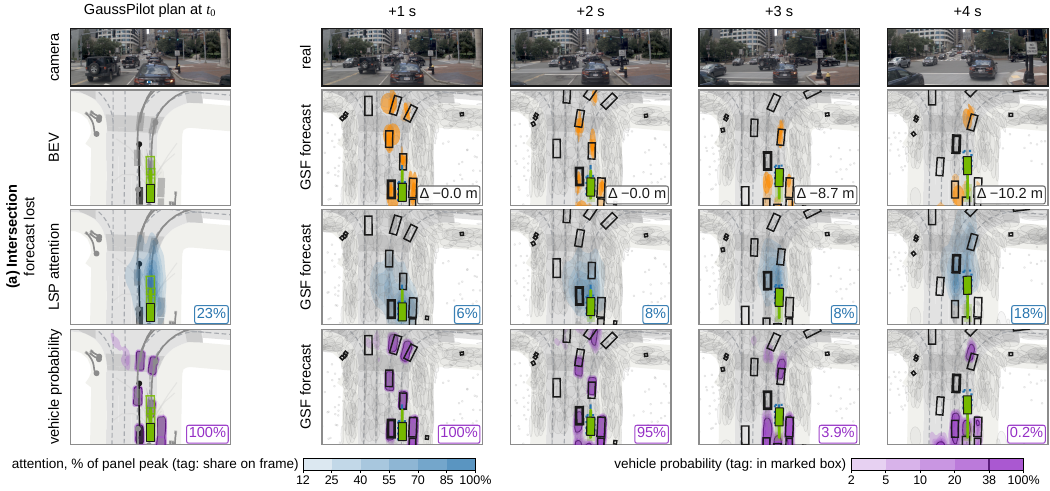}\\[2pt]
\includegraphics[width=.98\linewidth]{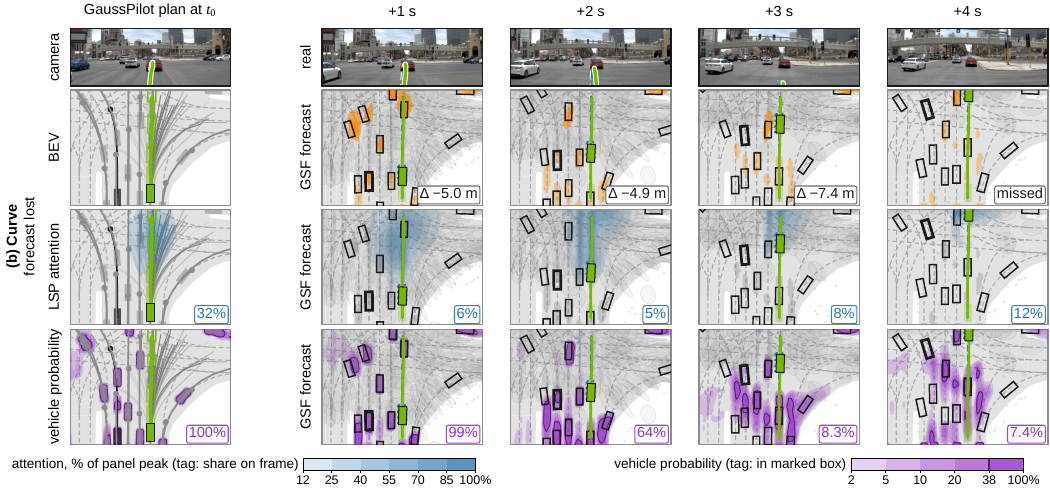}
\caption{\textbf{Moving vehicles that GSF loses.} The layout follows Fig.~\ref{gps:fig:scenes_ref}. In (a), the vehicle next to the ego vehicle starts moving and reaches 4.8\,m/s. GSF predicts that it stays in place. At $+3$\,s, $P_{\rm veh}$ in its annotated box is 4\%. At $+4$\,s, the score falls below 1\%. In (b), the marked vehicle accelerates from 2.8 to 7.6\,m/s on a curve. The forecast falls 5 to 7\,m behind and loses the vehicle at $+4$\,s. The peak $P_{\rm veh}$ in its box is 8\% at $+3$\,s and 7\% at $+4$\,s. The selected trajectory has a PDMS of 1 in both scenes.}\label{gps:more_lost}
\end{figure*}

\begin{figure*}[p]
\centering
\includegraphics[width=.98\linewidth]{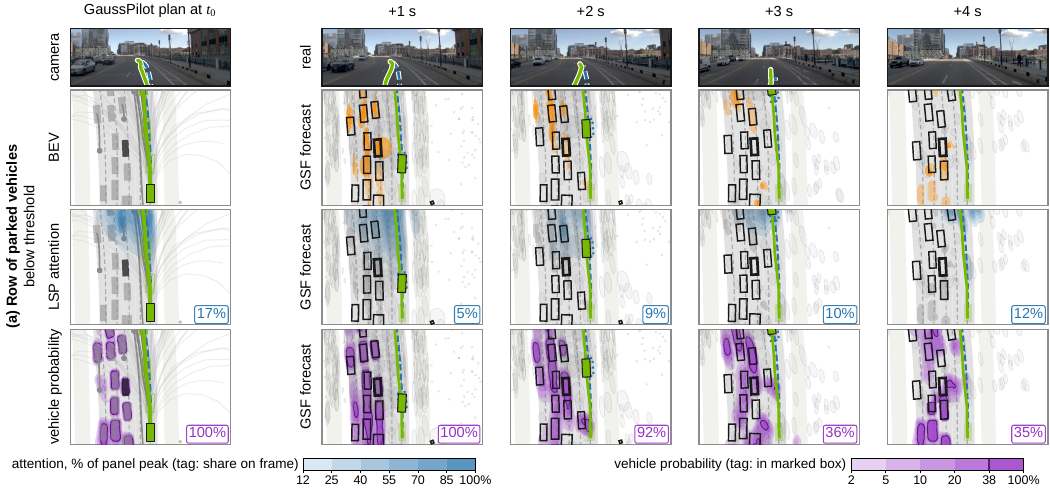}\\[2pt]
\includegraphics[width=.98\linewidth]{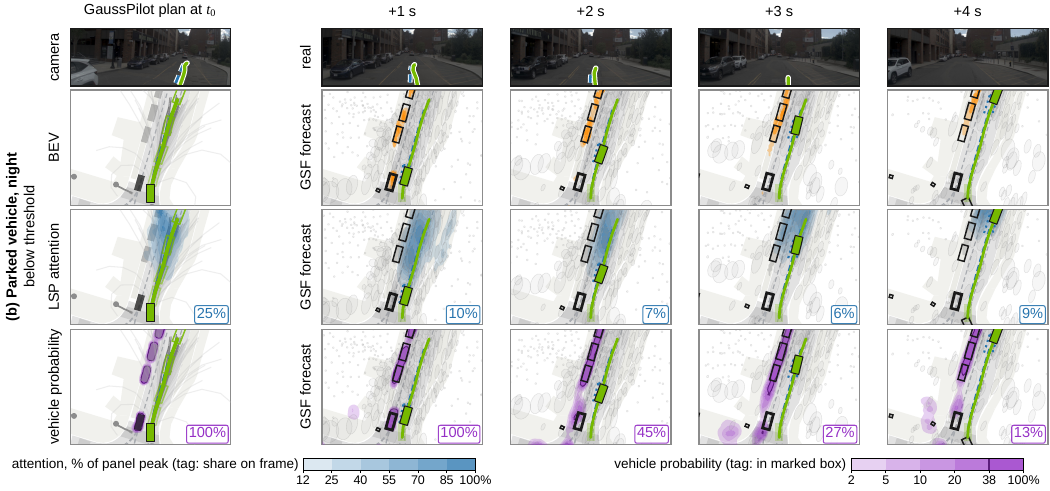}
\caption{\textbf{Stationary vehicles below the decoding threshold.} The layout follows Fig.~\ref{gps:fig:scenes_parked}. In both scenes, the ego vehicle passes the parked vehicle within the first two seconds. The decoder misses the vehicle at $+3$ and $+4$\,s. At these two times, $P_{\rm veh}$ in its box is 36\% and 35\% in (a), and 27\% and 13\% in (b). The selected trajectory has a PDMS of 1 in both scenes.}\label{gps:more_parked}
\end{figure*}

Figures~\ref{gps:more_moving} to \ref{gps:more_parked} show the forecast errors described in Sec.~\ref{gps:scenes} for the random sample of 300 scenes from Sec.~\ref{gps:evidence}. We consider annotated vehicles at least 3\,m long that the decoder detects at $t_0$. In 42 scenes, the position error for a moving vehicle reaches at least 2.5\,m in at least two of the four forecast frames (Fig.~\ref{gps:more_moving}). In 17 scenes, the forecast misses a moving vehicle in at least two frames and $P_{\rm veh}$ in its box is at most 10\% (Fig.~\ref{gps:more_lost}). In 17 scenes, a stationary vehicle falls below the decoding threshold in at least two frames, but $P_{\rm veh}$ in its box stays at or above 10\% (Fig.~\ref{gps:more_parked}). In 12 of these 17 scenes, the forecast loses the stationary vehicle only after the ego vehicle has passed it.

\begin{figure*}[p]
\centering
\includegraphics[width=.98\linewidth]{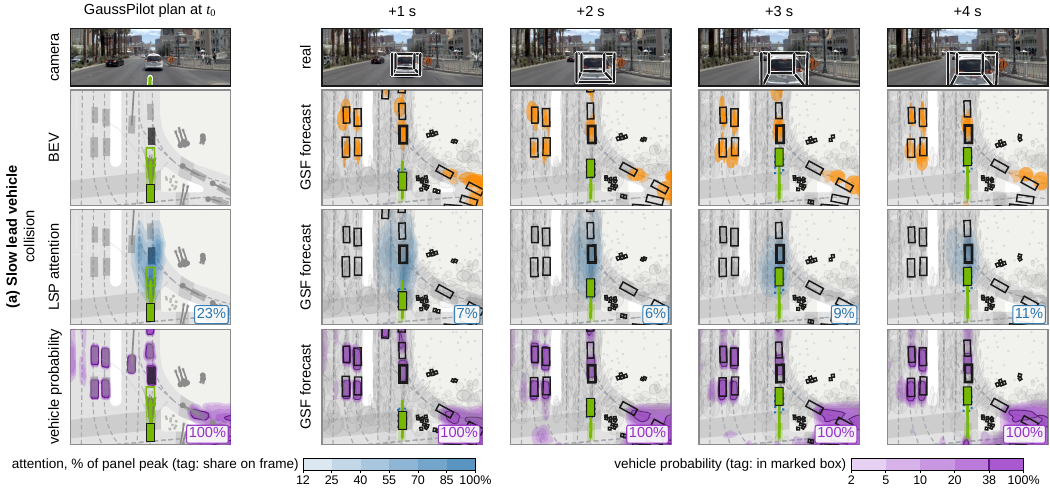}\\[2pt]
\includegraphics[width=.98\linewidth]{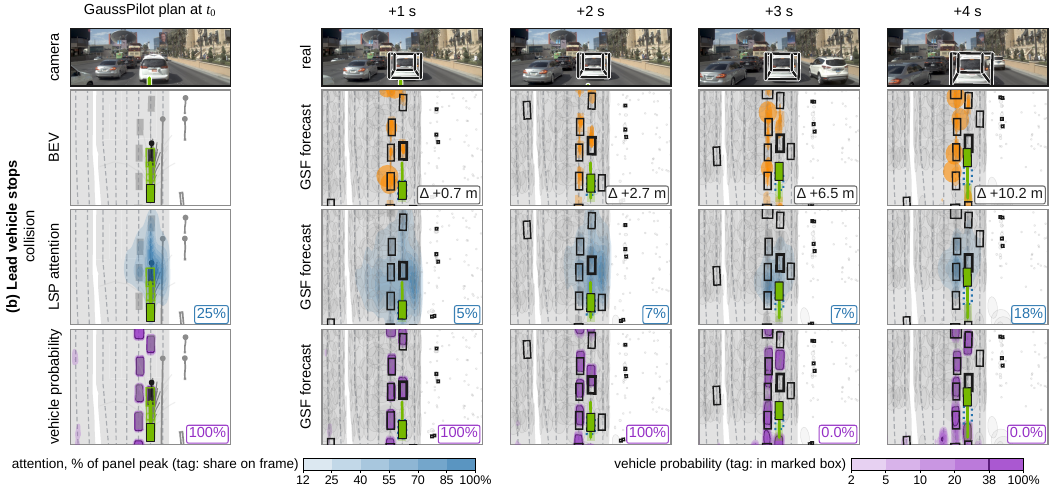}
\caption{\textbf{Two collisions in the random sample.} The layout follows Fig.~\ref{gps:fig:scenes_ref}. In (a), the lead vehicle moves only 0.6\,m in four seconds, so we omit the displacement label as in Fig.~\ref{gps:fig:scenes_parked}. GSF predicts that it stays in place. The peak $P_{\rm veh}$ in its box is 100\% at every forecast time. The selected trajectory closes the gap, and the simulated ego vehicle hits the lead vehicle at $+3.9$\,s. In (b), the lead vehicle slows from 1.8\,m/s to a stop. GSF places it 10.2\,m too far ahead at $+4$\,s. The peak $P_{\rm veh}$ in its annotated box is 0\% from $+3$\,s onward. In both scenes, LSP predicts a no-collision score of 1.00 for the selected trajectory.}\label{gps:more_fail}
\end{figure*}

The selected trajectory collides with another road user in six of the 300 scenes. Figure~\ref{gps:more_fail} shows two examples. In (a), GSF correctly forecasts that the lead vehicle stays in place. In (b), the lead vehicle stops, but GSF predicts that it keeps moving. These correspond to cases (a) and (b) in Sec.~\ref{gps:failure}.

\section{Failure cases and future directions}\label{gps:failure}

\begin{figure*}[t]
\centering
\includegraphics[width=\linewidth]{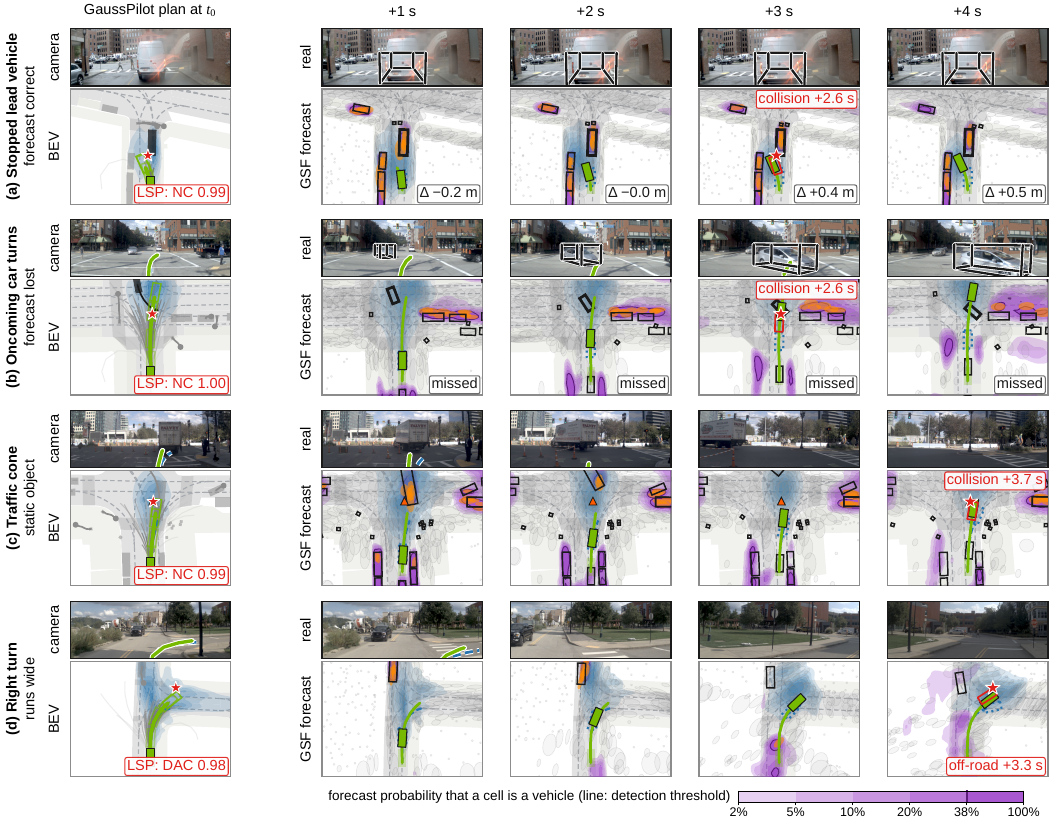}
\caption{\textbf{Failure cases.} As in Fig.~5 of the main paper, the first column shows the selected plan (green) and the recorded human trajectory (dotted blue) at $t_0$. The remaining columns show the logged camera views and GSF forecasts from $+1$ to $+4$\,s. Black boxes show annotated road users. Blue shading shows the cross-attention of the LSP waypoint query at each time. Purple shows the vehicle probability $P_{\rm veh}$ implied by the decoder score in each cell (Eq.~\eqref{gps:eq:calib}). Orange marks Gaussians whose vehicle score exceeds the detection threshold. The red star marks the failure location, and the red box shows the simulated ego vehicle at that time. The red label at $t_0$ gives the predicted sub-score for the selected plan. In (c), the orange triangle marks the traffic cone.}\label{gps:failfig}
\end{figure*}

On \texttt{navtest}, the selected plan results in an at-fault collision with a road user in 255 of 12{,}146 scenes. These scenes receive a score of zero for no at-fault collisions (NC). The road user is a vehicle in 236 scenes, a pedestrian in 13, and a cyclist in 6. In 11 other scenes, the plan hits only a static object and receives an NC of 0.5. The plan leaves the drivable area in 147 scenes. These counts yield an NC of 97.9 and a drivable-area compliance (DAC) of 98.8 in Table~1 of the main paper.

The 64 candidates contain a trajectory that neither collides nor leaves the drivable area in 98\% of the collision scenes and in 96\% of the departures, and selecting among them by simulator scores gives 99.3 PDMS. LSP also attends to the failure location, which is among the top 3\% of locations by attention in ten of twelve failure scenes that we inspected. The failures therefore concern the evidence that LSP finds there.

We group the failures by this evidence. As in Table~\ref{gps:tab:forecast}, a frame covers a road user if its box contains a decoded cell of a vehicle or a vulnerable road user. We assign a failure to the \emph{evaluator} if the forecast frame nearest to the failure covers the road user, to the \emph{forecast} if only the current frame $t_0$ covers it, and to the scene \emph{representation} if neither does. Static objects and road boundaries do not move, so either frame counts for them. The first two groups are the components named in the conclusion of the main paper. Of the collisions with road users, 38\% fall in the evaluator group, 42\% in the forecast group, and 20\% in the representation group. Fig.~\ref{gps:failfig} shows examples.

\paragraph{The forecast is correct, but the plan leaves too little margin (a, d).}
The scene memory holds the road user, and a safe candidate exists in every collision scene. This group contains 81\% of the collisions with stopped road users, whose speed, rounded to the nearest 0.1\,m/s, is below 0.5\,m/s. In (a), GSF keeps the van in place. The selected plan travels 6.7\,m and clips the corner of the van at $+2.6$\,s, where the human driver travels 2.5\,m. LSP gives this plan an NC of $0.99$ and a progress score of $0.97$. A candidate that stops after 5.3\,m receives $1.00$ and $0.91$. In 90\% of the collisions in this group, the selected plan is longer than the safe candidate that LSP rates highest. In (d), the plan takes a right turn faster than the human driver and leaves the drivable area by up to 0.7\,m. The current frame marks this location as outside the drivable area, as in 19\% of the departures, and LSP predicts a DAC of $0.98$. This is the balance between collision-related metrics and ego progress described in the Limitations of the main paper.

\emph{Future direction:} the agentic, multi-model framework proposed in the main paper, with evaluators specialized for different driving modes. An LSP for dense or stopped traffic could weigh clearance above progress, using the obstacles that the scene memory already holds. A simple first step is a risk-sensitive aggregation of the LSP sub-scores that weighs the safety terms more strongly than $\Phi$.

\paragraph{Forecast with a single future loses a moving road user (b).}
GSF predicts one future per scene (Eqs.~(1) and (2) of the main paper). When the next move of a road user is still open at $t_0$, this single future can pick the wrong outcome, and then the decoder detects little vehicle evidence at the road user’s true location. In (b), an oncoming car may go straight or turn across the ego lane. It is clearly seen at $t_0$ ($P_{\rm veh}=0.98$). GSF forecasts that it does not turn. The car turns, and from $+1$\,s onward $P_{\rm veh}$ at its true position is at most $0.01$. LSP finds an empty path and predicts an NC of $1.00$. This group accounts for 58\% of the collisions with moving road users. A stationary vehicle below the threshold still leaves graded evidence in the tokens (Sec.~\ref{gps:prob}), whereas the forecast of a moving road user in the wrong direction may leave little evidence for the decoder at its true location.

\emph{Future direction:} a GSF that predicts several possible futures, so that moving road users also keep graded evidence. For example, for the oncoming car in (b), one future would keep it on its lane and another would let it turn, each with its own likelihood. LSP already attends to all forecast frames, so a path that crosses any likely future would receive a lower score.

\paragraph{Neither the current frame nor the forecast shows the failure location (c).}
For 73\% of the road users in this group, the road user is still outside the area that the current frame covers at $t_0$. All 11 static-object scenes fall in this group. The objects are cones and generic objects smaller than 1\,m, and the decoder identifies none of them as static. In (c), the ego vehicle clips a traffic cone at $+3.7$\,s, and LSP predicts an NC of $0.99$. Across all candidates that hit a static object, the mean predicted NC is $0.57$, close to the $0.5$ that the simulator assigns. This suggests that LSP has learned the penalty and lacks the evidence in these scenes. In 81\% of the departures, the decoded drivable area still contains the location where the plan leaves it, and half of the departures cross the boundary by at most 0.2\,m.

\emph{Future direction:} a scene representation with a longer range ahead of the ego vehicle and finer geometry near the driving corridor, so that distant road users, objects below 1\,m, and road boundaries enter the scene memory.

\end{document}